\ifdefined\pdftexversion\pdfoutput=1 \fi
\documentclass{article}
\usepackage{microtype}
\usepackage{graphicx}
\usepackage{booktabs}
\usepackage{hyperref}
\usepackage[T1]{fontenc}  %
\usepackage[preprint]{icml2026}
\usepackage{xurl}
\usepackage{amsmath,amssymb,mathtools,amsthm}
\usepackage[capitalize,noabbrev]{cleveref}
\usepackage{xcolor}
\usepackage{adjustbox}
\usepackage{colortbl}
\usepackage{enumitem}
\setlist[itemize]{leftmargin=*,topsep=2pt,itemsep=1.5pt,parsep=0pt}
\usepackage{algorithm}
\usepackage{algorithmic}
\definecolor{oursrow}{HTML}{EEEBFB}  %
\usepackage{float}

\theoremstyle{plain}
\newtheorem{proposition}{Proposition}
\theoremstyle{remark}
\newtheorem{remark}{Remark}

\newcommand{\Ent}{\mathcal{H}}
\newcommand{\E}{\mathbb{E}}
\newcommand{\Cov}{\mathrm{Cov}}
\newcommand{\Scomp}{S_{\mathrm{comp}}}
\newcommand{\Swithin}{S_{\mathrm{within}}}
\newcommand{\Tself}{T_{\mathrm{self}}}
\newcommand{\Tspill}{T_{\mathrm{spill}}}
\newcommand{\Thist}{T_{\mathrm{hist}}}

\newcommand{\Ssharellama}{96}
\newcommand{\Swithinsharellama}{33--39}
\newcommand{\avgFiveEntW}{42.3}
\newcommand{\avgFiveGrpo}{41.5}
\newcommand{\avgFiveScope}{41.4}
\newcommand{\avgSevenClipcov}{42.4}
\newcommand{\avgSevenGated}{42.9}
\newcommand{\avgSevenGrpo}{42.0}
\newcommand{\avgSevenScratch}{42.8}
\newcommand{\comparedList}{GRPO, KL-Cov, Clip-Cov and SCOPE-RL}
\newcommand{\earlySshareTis}{91--97}
\newcommand{\effValidEntW}{0.36}
\newcommand{\effValidGrpo}{0.04}
\newcommand{\entHGarbled}{7.8}
\newcommand{\entWSexplN}{2/3}
\newcommand{\entWSoneJumpS}{+3.49}
\newcommand{\entWSoneJumpW}{$-$0.03}
\newcommand{\entWStwoGarbled}{4.0--6.0}
\newcommand{\entWStwoMaxH}{0.84--0.87}
\newcommand{\explN}{6}
\newcommand{\greedyFiveScope}{43.0}
\newcommand{\lateWshareGrpoTis}{79}
\newcommand{\scratchMaxH}{0.33}
\newcommand{\sevenSshareGrpo}{81}
\newcommand{\stepHeldout}{0.89--0.91}
\newcommand{\stepHist}{49--78}
\newcommand{\stepLaw}{11/11 and 17/17}
\newcommand{\stepOther}{21--52}
\newcommand{\stepSelfMax}{1.2}
\newcommand{\stepSelfPerResp}{21--37}

\icmltitlerunning{An Entropy Ledger for Reinforcement Learning with Verifiable Rewards}

\begin{document}
\twocolumn[
  \icmltitle{Where Does the Entropy Go? \\ An Entropy Ledger for Reinforcement Learning with Verifiable Rewards}
  \begin{icmlauthorlist}
    \icmlauthor{Runguo Li}{uiuc}
  \end{icmlauthorlist}
  \icmlaffiliation{uiuc}{University of Illinois Urbana-Champaign}
  \icmlcorrespondingauthor{Runguo Li}{runguol2@illinois.edu}
  \icmlkeywords{reinforcement learning, verifiable rewards, policy entropy, exploration, LLM reasoning}
  \vskip 0.3in
]
\printAffiliationsAndNotice{}

\begin{abstract}
Entropy collapse is the standard warning sign of lost exploration in reinforcement learning with verifiable rewards (RLVR). The theory that explains it, and the methods built to counter it, describe how a policy-gradient step reshapes the next-token distribution at a fixed state. The monitored entropy is averaged over the policy's own rollouts, so it also moves when the policy visits different states. We introduce the \emph{entropy ledger}, an exact and directly measurable split of the monitored entropy change into a within-state term $W$ and a selection term $S$, each itemized by its source. Across eight training recipes and three models, the ledger yields three findings. (i) Early entropy collapse is selection: $S$ carries over 90\% of the drop in the first 100 steps of every three-seed run. (ii) The within-state change is carried by the shared network: a response's own update, the quantity that token-level theories describe, contributes under 2\% of $W$. (iii) Existing entropy-control methods act on $W$, whereas entropy explosions enter through $S$. These findings prescribe WISE, a controller that holds $W$ at zero with an adaptive entropy bonus and gates the bonus on $S$. On Qwen2.5-Math-1.5B, WISE attains the highest average accuracy on five mathematics benchmarks among \comparedList, and its selection gate removes the entropy explosions that within-state control alone produces in every seed.\end{abstract}

\section{Introduction}
\label{sec:intro}

\begin{figure*}[t]
\centering
\includegraphics[width=\textwidth]{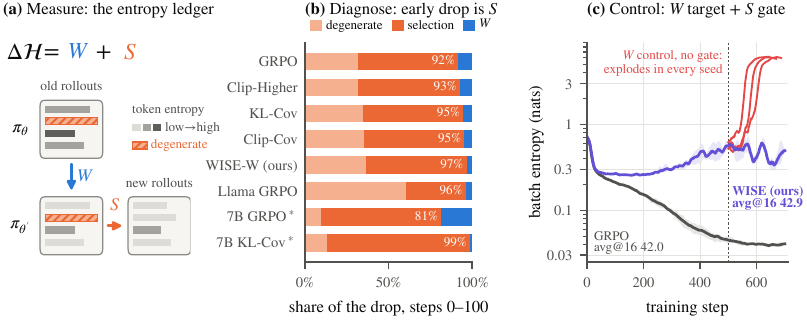}
\caption{\textbf{Account first, then control.} (a) \emph{Measure} (schematic). The entropy ledger splits the monitored change $\Delta\Ent$ exactly into $W$, the new policy scored on the old rollouts (same states, the bars get lighter), and $S$, the move to the new policy's own rollouts (new states, the degenerate response is gone). Bars: responses, shaded by token entropy. (b) \emph{Diagnose.} In the first 100 steps, selection (removal of degenerate responses plus selection among normal ones) carries most of the drop for every recipe (mean of three seeds; $^\ast$one seed). (c) \emph{Control.} GRPO loses entropy throughout training, and holding $W$ at zero without watching $S$ ends in an entropy explosion in every seed. WISE controls $W$ (R2) and gates on $S$ (R3): its entropy stays bounded and it reaches the highest avg@16 (three seeds per method).}
\label{fig:main}
\end{figure*}

Reinforcement learning with verifiable rewards (RLVR) trains a language model on problems whose final answers can be checked automatically, typically with group-relative policy optimization (GRPO; \citealp{shao2024deepseekmath}) or one of its variants \citep{yu2025dapo,liu2025understanding}. Across these recipes, the entropy of the policy's token distribution falls sharply early in training. The fall is read as a loss of exploration: it coincides with a shrinking coverage of correct solutions at large sampling budgets \citep{yue2025limit}, and validation accuracy has been fitted as a function of entropy \citep{cui2025entropy}. Many methods therefore keep entropy up, through clipping \citep{yu2025dapo,cui2025entropy,park2025cliplow}, token selection \citep{wang2025beyond}, advantage shaping \citep{cheng2026reasoning,gu2026asymmetric,zhang2026polarity} or adaptive regularization \citep{he2025skywork,zhang2025aer}.

The theory behind these methods describes the distribution \emph{at a fixed state}: for a softmax policy with independent logits per state, one policy-gradient step changes the entropy at a state by minus the covariance between the log-probabilities of the tokens and their logit updates \citep{cui2025entropy}, with refinements for each sampled token \citep{hao2026rethinking,wang2026entropy,zhang2026polarity} and for the balance across a batch \citep{xu2026entropyflow}. The quantity on the training dashboard is a different one: the token entropy averaged over the policy's own rollouts. It moves through two further channels. The policy starts to visit other states, and an update computed on one response changes the distribution at every other state through the shared parameters. How much of an entropy change belongs to each channel decides what it means and how to control it. \emph{Where does the entropy go?}

We answer this question with an \emph{entropy ledger} (\cref{fig:main}a, \cref{sec:ledger}). The ledger splits the monitored change between two checkpoints exactly into a within-state term $W$, the change of the policy on a fixed set of rollouts, and a selection term $S$, the change caused by the shift of the rollout distribution, and it estimates both terms directly from rollouts. Two first-order expansions itemize the entries: $W$ by the source of the update (the response's own gradient, which is the \emph{self} term that existing theories describe, the other responses of the batch, and the optimizer's momentum), and $S$ by the covariance between the excess entropy of a response and the change of its log-probability. Applied to eight training recipes on Qwen2.5-Math-1.5B, Qwen2.5-Math-7B and Llama-3.2-3B-Instruct, the ledger yields three findings.
\begin{itemize}
\item \textbf{Early entropy collapse is selection.} In the first 100 steps, $S$ carries \earlySshareTis\% of the entropy drop in every three-seed run (\cref{fig:main}b). About a third of the drop removes degenerate responses, and the rest moves the policy towards responses that were already confident. The finding holds across model families, model sizes and measurement variants.
\item \textbf{The within-state change is carried by the shared network.} Per step, a response's own update contributes less than 2\% of $W$. The rest comes from updates computed on other responses and from the optimizer's momentum, and responses that contributed no gradient sharpen about 90\% as much as the trained ones. Token-level theories are the tabular special case of the ledger and describe a small part of $W$.
\item \textbf{Entropy control acts on $W$; explosions enter through $S$.} Clip-Higher, KL-Cov and Clip-Cov share the early selection term and differ in $W$, in the same order in every seed. Under stable training $W$ carries \lateWshareGrpoTis\% of GRPO's late drop, while every entropy explosion we observe rises through $S$.
\end{itemize}

The findings prescribe a controller (\cref{sec:method}). A target on the total entropy fights the early selection, which mostly prunes degenerate behaviour, and a controller that watches only $W$ cannot see an explosion that starts in $S$. WISE (within-state, selection-gated entropy control) therefore treats the two entries separately: it holds $W$ at zero through the coefficient of an entropy bonus, with $W$ measured online by one forward pass, and switches the bonus off while the cumulative selection is positive. On Qwen2.5-Math-1.5B under the public protocol of \citet{liu2025understanding}, within-state control alone reaches the highest avg@16 of the compared methods at step 500 and then explodes in every seed when training continues (\cref{fig:main}c). With the selection gate no seed explodes, and WISE keeps the lead at step 700 (\avgSevenGated\ avg@16, against \avgSevenGrpo\ for GRPO and \avgSevenClipcov\ for the strongest baseline, Clip-Cov).
\textbf{Contributions.} (i) \emph{A measurement tool}: the entropy ledger, with estimators for the exact split of the monitored entropy change and for a per-step itemization of the within-state term, validated by a closure test on all 60 measured steps. (ii) \emph{A revised picture of entropy dynamics in RLVR}: early collapse is selection, within-state sharpening is carried by cross-state coupling and momentum, and explosions enter through selection; token-level theories are the tabular self term of the ledger. (iii) \emph{A ledger-derived controller}: WISE attains the best avg@16 among the compared methods at steps 500 and 700{} and prevents the explosions of within-state control.
\section{Related Work}
\label{sec:related}

\textbf{Entropy and exploration in RLVR.} GRPO \citep{shao2024deepseekmath} and its variants DAPO \citep{yu2025dapo} and Dr.~GRPO \citep{liu2025understanding} are the standard recipes for RLVR on mathematical reasoning. Whether RLVR expands or only sharpens the base model's reasoning is debated \citep{yue2025limit,zhou2026inversion,liu2025prorl,gxchen2025kl}, and results on Qwen models with spurious rewards raise contamination concerns \citep{shao2025spurious,wu2025contamination}, which motivate our second model family.

\textbf{Token-level entropy theory and control.} \citet{cui2025entropy} derive the covariance law for a tabular softmax policy and propose Clip-Cov and KL-Cov, which suppress the updates of the tokens with the largest covariance. Refinements cover clipping \citep{hao2026rethinking,park2025cliplow}, the exact first-order effect of one sampled token \citep{wang2026entropy,zhang2026polarity}, the balance of updates within a batch \citep{xu2026entropyflow} and a mismatched sampler \citep{wang2026signlaw}. Methods built on these ideas update only high-entropy tokens \citep{wang2025beyond}, add entropy to the advantage \citep{cheng2026reasoning}, reweight positive and negative samples \citep{zhu2025surprising,gu2026asymmetric,jin2026revisiting}, or adapt an entropy-bonus coefficient or the sampling temperature to a target entropy \citep{he2025skywork,zhang2025aer,wang2026scope}; others reward rare or diverse outcomes \citep{he2025rewarding,song2025outcome,chen2025passk}. The ledger contains these tabular results as its self term (\cref{prop:spill}) and measures how much of the within-state change that term explains; WISE adapts an entropy-bonus coefficient with the measured within-state change as its signal and the selection term as its gate.

\textbf{Learning dynamics and coupling.} \citet{ren2024learning} decompose the per-example learning dynamics of supervised and preference fine-tuning. \citet{tomihari2026learning} use an empirical neural tangent kernel \citep{jacot2018ntk} to show that RL post-training raises confidence on similar inputs; \citet{fan2026sharpening} and \citet{ding2026collective} model collapse spreading through shared parameters on toy models; coupling between likelihoods \citep{deng2025lazy} and between task entropies \citep{hu2026eppo} has been observed in agentic RL. The per-step ledger quantifies this coupling for the token entropy of a language model under RLVR.

\textbf{Selection.} \citet{deng2025decomposing} observe that entropy falls fastest on negative samples; \citet{gai2025differential} attribute diversity collapse to selection and reinforcement biases; M-GRPO \citep{bai2025mgrpo} filters low-entropy trajectories, GEPO \citep{cheng2026gepo} shapes advantages by group entropy, and \citet{zhou2026locked} locate the narrowing of the solution space at the first tokens. \citet{liu2026nofreelunch} derive collapse from an exponential tilt over strategies, and ExPPO \citep{jin2026exppo} shapes credit at the response level. \citet{lin2026tepo} state the split of \cref{prop:exact} to motivate sequence-level importance weights. Concurrently, \citet{yu2026rcea} stratify the entropy by reward and process validity, and \citet{fu2026vepo} compute it on valid trajectories, finding that high entropy can come from degenerate responses. To our knowledge, this paper is the first to measure the two terms of the split on a language model, to quantify the share of the self term in the within-state change, and to build an entropy controller on the two measurements.
\section{The Entropy Ledger}
\label{sec:ledger}

The ledger has two levels (\cref{tab:ledger}): an exact split of the monitored entropy change into two entries, and an itemization of each entry by its source.

\begin{table}[t]
\caption{The entropy ledger. Every entry is measured; the first-order items of $W$ are checked against the measured $W$.}
\label{tab:ledger}
\centering
\small
\begin{tabular}{@{}lll@{}}
\toprule
entry & change caused by & measured by \\
\midrule
$W$ & new policy on old rollouts & teacher forcing \\
\quad$\Tself$ & the response's own update & \\
\quad$\Tspill$ & updates of other responses & inner products \\
\quad$\Thist$ & optimizer momentum & \\
\midrule
$S$ & shift of the rollouts & fresh rollouts \\
\quad$\Scomp$ & shares of response categories & category counts \\
\quad$\Swithin$ & selection within a category & \\
\bottomrule
\end{tabular}
\end{table}

\subsection{An exact split of the monitored change}

A prompt $x\sim\mathcal D$ is answered by a response $y\sim\pi_\theta(\cdot\mid x)$; the state before token $t$ is $s_t=(x,y_{<t})$ and its token entropy is $H_\theta(s)=-\sum_a\pi_\theta(a\mid s)\log\pi_\theta(a\mid s)$. Let $\rho_\theta$ be the joint distribution of $(x,y)$. For a policy $\theta$ evaluated on rollouts from a distribution $\rho$, the token-mean entropy is
\begin{equation}
\Ent(\theta,\rho)=\frac{\E_{(x,y)\sim\rho}\big[e_\theta(x,y)\big]}{\E_{(x,y)\sim\rho}\big[|y|\big]},
\end{equation}
where $e_\theta(x,y)=\sum_{t=1}^{|y|}H_\theta(s_t)$ is the entropy sum of a response. This is the aggregation that RLVR training frameworks log \citep{sheng2024hybridflow}, and the monitored entropy at parameters $\theta$ is $\Ent(\theta,\rho_\theta)$.

\begin{proposition}[Exact split]\label{prop:exact}
For any two parameter vectors $\theta,\theta'$,
\begin{align*}
\underbrace{\Ent(\theta',\rho_{\theta'})-\Ent(\theta,\rho_\theta)}_{\Delta\Ent}
&=\underbrace{\Ent(\theta',\rho_\theta)-\Ent(\theta,\rho_\theta)}_{W\text{ (within-state)}}\\
&\quad+\underbrace{\Ent(\theta',\rho_{\theta'})-\Ent(\theta',\rho_\theta)}_{S\text{ (selection)}}.
\end{align*}
\end{proposition}
The identity follows by adding and subtracting $\Ent(\theta',\rho_\theta)$; \citet{lin2026tepo} state it to motivate sequence-level importance weights. We use it as a measurement, because each term is an expectation that rollouts estimate directly. $W$ evaluates the new policy on the old rollouts by teacher forcing: it is the change of the token distributions on a fixed set of states. $S$ evaluates the new policy on its own rollouts against the old ones: it is the change caused by which states are visited. Both terms are exact for any pair of checkpoints.

\textbf{An example.} Let a prompt have two kinds of responses of equal length, a confident derivation with token entropy $0.1$ and a hesitant one with token entropy $1.0$, sampled equally often. If training moves the sampling to $90\%$ confident responses and leaves every token distribution unchanged, the monitored entropy falls from $0.55$ to $0.19$ nats. The whole drop is $S$, $W=0$, and a theory of the distribution at a fixed state predicts no change at all. The ledger separates this case from genuine sharpening, in which the same drop would appear in $W$.

\begin{remark}[Order and window length]\label{rem:window}
The opposite order, $W'=\Ent(\theta',\rho_{\theta'})-\Ent(\theta,\rho_{\theta'})$, gives another exact split. Over a window of several steps, a state that is first visited inside the window and sharpened there contributes to $S$. Our window ledgers span 50 or 100 training steps; \cref{sec:early} verifies the shares with five-step windows and with the opposite order, and the per-step ledger measures single steps.
\end{remark}

\subsection{Itemizing the within-state term}

Shared parameters let an update computed on one response move the distribution at every state. The first expansion attributes $W$ to the sources of the update.

\begin{proposition}[Self and spillover, first order]\label{prop:spill}
Write the update as a sum over source groups $\Delta\theta=\sum_g\Delta\theta_g$ (the tokens of one response; the momentum carried over from earlier steps; weight decay), exactly linear for SGD and linear for Adam once the preconditioner of the step is fixed. Then $W=\Tself+\Tspill+\Thist+O(\|\Delta\theta\|^2)$, where $\Thist$ is the effect of the momentum and
\begin{align*}
\Tself&=\E_{s}\big[\langle\nabla_\theta H_\theta(s),\Delta\theta_{g(s)}\rangle\big],\\
\Tspill&=\E_{s}\Big[\textstyle\sum_{g\neq g(s)}\langle\nabla_\theta H_\theta(s),\Delta\theta_g\rangle\Big],
\end{align*}
where $s$ ranges over the states of $\rho_\theta$ with token-mean weights and $g(s)$ is the response containing $s$. In terms of the logit-space empirical NTK $K(s',s)=J_{s'}J_s^\top$, a policy-gradient update from state $s$ (sampled token $k_s$, advantage $A_s$, step size $\eta$) changes the entropy at $s'$ by
\begin{multline*}
\Delta H(s')\big|_s\approx-\eta A_s\\
\cdot\Cov_{a\sim\pi(\cdot\mid s')}\Big(\log\pi(a\mid s'),\ \big[K(s',s)(e_{k_s}-p_s)\big]_a\Big).
\end{multline*}
\end{proposition}
With $s'=s$ and $K=I$ this is $-\eta A_s\big(S_{k_s}-\E_{i\sim p}[S_i]\big)$ with $S_i=p_i(H+\log p_i)$, the one-token result of \citet{wang2026entropy} and \citet{zhang2026polarity}; its expectation over the sampled token gives the covariance law of \citet{cui2025entropy} (\cref{app:derivations}). The existing theories are therefore the tabular self term of the ledger. $\Tspill$ and $\Thist$ are what shared parameters add: in a tabular policy, updates from other states, and momentum from gradients of earlier batches on other states, leave the distribution at $s$ unchanged.

\subsection{Itemizing the selection term}

\textbf{Composition and within-category selection.} Part of the selection is the elimination of degenerate responses. To separate it, we partition responses into categories $c$ (normal; truncated at the length limit; more than 10\% non-ASCII characters) with token shares $w_c(\rho)$ and in-category token-mean entropies $h_c(\theta,\rho)$. Then $S=\Scomp+\Swithin$ with
\begin{align}
\Scomp&=\sum_c\big(w_c(\rho_{\theta'})-w_c(\rho_\theta)\big)\,h_c(\theta',\rho_\theta),\\
\Swithin&=\sum_c w_c(\rho_{\theta'})\big(h_c(\theta',\rho_{\theta'})-h_c(\theta',\rho_\theta)\big).
\end{align}
$\Scomp$ is the change from the shift between categories at fixed in-category entropy, and $\Swithin$ the change from selection inside each category (\cref{app:derivations}).

\begin{proposition}[Selection law, first order]\label{prop:selection}
Let $g(x,y)=\langle\nabla_\theta\log\pi_\theta(y\mid x),\Delta\theta\rangle$ and let $\tilde e(x,y)=e_{\theta'}(x,y)-\Ent(\theta',\rho_\theta)\,|y|$ be the excess entropy of a response over the token-mean. Then
\begin{equation*}
S=\frac{\E_x\Cov_{y\sim\pi_\theta(\cdot\mid x)}\big(\tilde e(x,y),\,g(x,y)\big)}{\E_{\rho_\theta}|y|}+O(\|\Delta\theta\|^2).
\end{equation*}
\end{proposition}
Selection lowers the entropy when the responses that gain probability are the confident ones. If every response moved like an independent arm whose log-probability changes by $\eta A(x,y)$ (the response-level natural-gradient limit), then $g\approx\eta A$ and the sign of $S$ would be the sign of the within-prompt covariance between excess entropy and reward, which is negative when correct responses are more confident than incorrect ones, as reported for RLVR models \citep{deng2025decomposing,jin2026revisiting}. \Cref{sec:law} tests both the law with measured $g$ and this arm limit.

\subsection{Estimators}

\textbf{Window ledger.} We fix a probe set of 512 training prompts and sample eight responses per prompt from each checkpoint with the training sampler. For consecutive checkpoints we compute, by teacher forcing, the entropy of each checkpoint on its own samples and of the later checkpoint on the samples of the earlier one. $W$, $S$, $\Scomp$ and $\Swithin$ follow from ratios of sums, with confidence intervals from 1000 bootstrap resamples of the prompts. The probe evaluates the policy exactly as it generates the training data (\cref{app:details}).

\textbf{Per-step ledger.} To itemize $W$, we replay single training steps from the checkpoint before the step and the logged batch, and split the optimizer update into the contributions of each response, of the momentum and of weight decay. For anchor responses from 16 prompts of the batch, each term of \cref{prop:spill} is the exact inner product of the gradient of the response's entropy sum with the update of one source; inner products are needed because finite differences cannot resolve the share of a single response in an update at a learning rate of $10^{-6}$. $W$ is measured independently by teacher forcing, so the closure $W\approx\Tself+\Tspill+\Thist$ tests the first-order expansion. The selection term of a single step is estimated from held-out responses with importance weights between the two policies, corrected at second order (\cref{app:stepledger}).
\section{Experimental Setup}
\label{sec:setup}

\textbf{Models, data and reward.} Our main model is Qwen2.5-Math-1.5B \citep{yang2024qwen25math}, trained from the base model (zero-RL). Qwen2.5-Math-7B tests a larger model and Llama-3.2-3B-Instruct \citep{grattafiori2024llama3} a second model family. Training prompts come from DAPO-Math-17k \citep{yu2025dapo}, deduplicated to 16{,}898 problems of which 500 are held out for validation; the test sets are never used for selection. The reward is 1 if the final boxed answer is equivalent to the reference under Math-Verify \citep{mathverify} and 0 otherwise.

\textbf{Training recipes.} All runs share one configuration: 256 prompts with 8 responses each per step, four updates per batch, AdamW with a constant learning rate of $10^{-6}$, sampling temperature 1, and no KL or entropy regularization (\cref{app:details}). On this configuration we compare GRPO with PPO-style clipping \citep{schulman2017ppo}, Clip-Higher and DAPO \citep{yu2025dapo}, KL-Cov and Clip-Cov \citep{cui2025entropy}, and two controllers of the total entropy: SCOPE-RL \citep{wang2026scope} and an entropy bonus steered to a target entropy{} (H-target; \citealp{he2025skywork,zhang2025aer}). Hyperparameters follow the original papers. Token-level truncated importance sampling (TIS; \citealp{yao2025tis}) corrects the mismatch between the token probabilities of the sampler and of the trainer, which otherwise destabilizes long runs (\cref{app:repro}). Method and Llama runs use TIS; the ledger is measured with and without it.

\textbf{Measurements.} The window ledger covers three seeds per recipe on Qwen2.5-Math-1.5B and Llama and one seed per recipe at 7B. The per-step ledger covers GRPO and Clip-Higher at every tenth step of the first 300. The method comparison trains three seeds per method for 500 steps and continues them to step 700. \Cref{app:details} lists all runs.

\textbf{Evaluation.} We use the public protocol of \citet{liu2025understanding}: AIME24, AMC, MATH500, Minerva and OlympiadBench with their prompt template, answer grader and token limit. We report the five-benchmark average over 16 samples at temperature 0.6 (avg@16) as the main metric, with greedy accuracy and unbiased pass@$k$ \citep{chen2021codex} from 64 such samples. Our pipeline reproduces the reported greedy scores of the base model (24.2, reported 24.2) and of the public Oat-Zero-1.5B checkpoint (41.3, reported 42.1). Differences between methods are tested with a paired bootstrap over problems, stratified by benchmark, and in a second version over problems and seeds.
\section{What the Ledger Reveals}
\label{sec:results}

\begin{figure*}[t]
\centering
\includegraphics[width=\textwidth]{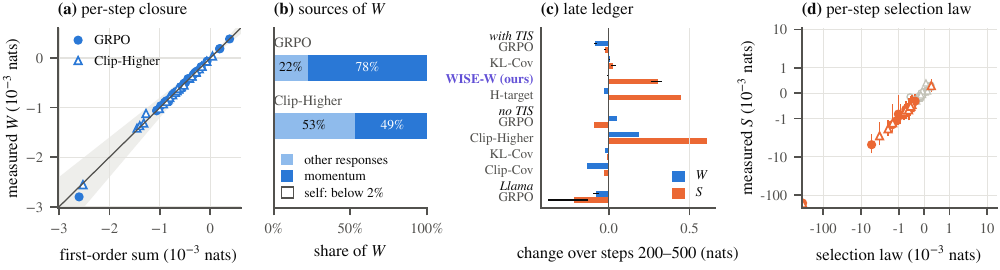}
\caption{\textbf{The ledger closes per step, places $W$ in the shared network and predicts the sign of $S$.} (a) Per-step closure: first-order terms of \cref{prop:spill} against the independently measured $W$ ($y=x$, band $\pm20\%$). (b) Sources of $W$ per step. (c) Ledger of steps 200--500 (mean over seeds, bar: seed range; no TIS: seed 0; all windows in \cref{tab:long}). (d) Selection law of \cref{prop:selection} with measured $g$ against the importance-weighted $S$ (95\% intervals; grey: not significant).}
\label{fig:ledger}
\end{figure*}

The three findings cover the three phases of a run: the early collapse, the late collapse and the explosions. Each ends with its implication, a design rule of \cref{sec:method}.

\subsection{Finding 1: early entropy collapse is selection}
\label{sec:early}

In the first 100 training steps the monitored entropy of Qwen2.5-Math-1.5B falls to about a third of its initial value. The ledger attributes \earlySshareTis\% of this drop to $S$ in each of the 24 three-seed runs (\cref{fig:main}b, \cref{tab:seeds,tab:long}). The within-state term, the one that fixed-state theories describe, carries the rest.

\textbf{What is selected.} About a third of the early drop is a change of composition. The base model spends about 9\% of its response tokens on responses dominated by non-ASCII characters, which earn no reward, and within 50 steps these responses almost vanish; truncated responses shrink in the same way. Most of the rest, about 60\% of the drop, is selection among responses of the same category: the policy moves towards normal responses that were already more confident. Early entropy collapse records the policy choosing among behaviours it already had.

\textbf{Generality and robustness.} The same picture holds at 7B, where $S$ carries \sevenSshareGrpo\% of GRPO's early drop (\cref{tab:7b}), and on Llama-3.2-3B-Instruct, a second model family that starts from a more degenerate distribution and where $S$ carries \Ssharellama\% (\cref{app:drift}). The share stays between 87\% and 94\% under every change of measurement we tried: equal weights for all responses, five-step windows, the reversed order of the split, and rollouts sampled in full precision (\cref{tab:seeds,tab:windows}).

\emph{Implication (R1).} The early drop mostly removes unrewarded behaviour and concentrates the policy on responses it already preferred. A controller should let it run; a target on the total entropy opposes it.

\subsection{Finding 2: the within-state change is carried by the shared network}
\label{sec:spill}

The first-order expansion of \cref{prop:spill} closes on every measured step: its terms reconstruct the independently measured $W$ within 20\% on all 60 steps of GRPO and Clip-Higher (\cref{fig:ledger}a, \cref{tab:step}). The itemization is therefore quantitative, and it places almost none of $W$ in the self term (\cref{fig:ledger}b). The response's own update, the quantity that token-level theories describe, contributes at most \stepSelfMax\% of $W$. The rest comes from updates computed on the other prompts of the same step (\stepOther\%) and from the optimizer's momentum, which carries the gradients of earlier batches (\stepHist\%). The self term is small by number, not by strength: per response, its own update moves its states \stepSelfPerResp\ times as much as the update of another prompt does, but the two thousand other responses of a step outweigh it.

A measurement without any expansion gives the same picture. On held-out responses, which contributed no gradient, $W$ is \stepHeldout\ times $W$ on the trained responses: within-state sharpening generalizes across states almost completely.

This changes how token-level methods should be read. The covariance laws describe the states an update was computed on, and these states carry little of $W$. KL-Cov and Clip-Cov do change $W$ (\cref{sec:methods}); with a self term this small, their effect reaches $W$ through the coupling to other states.

\emph{Implication (R2).} $W$ is a quantity of the whole network. A controller should measure it directly and steer it with a network-level signal.

\subsection{Finding 3: entropy control acts on $W$, and explosions enter through $S$}
\label{sec:methods}
\label{sec:late}

\textbf{Existing methods are within-state control.} In the first 100 steps, the four recipes of \cref{tab:seeds} share the selection term, with a spread across the seeds of one method as large as across methods. Clip-Higher, KL-Cov and Clip-Cov leave the term that dominates the early collapse unchanged. They differ in $W$, in the same order in every seed (GRPO, Clip-Higher, KL-Cov, Clip-Cov, from most to least negative), and the entropy at step 200 follows this order.

\textbf{Late collapse is within-state.} Once selection has run its course, the within-state term takes over. Under stable training, $W$ carries \lateWshareGrpoTis\% of GRPO's drop over steps 200--500 in each seed, and GRPO ends near zero entropy, while KL-Cov holds $W$ near zero over the same steps (\cref{fig:ledger}c). The fixed-state picture of entropy collapse describes this late phase, with the sharpening arriving through the shared network (\cref{sec:spill}). On Llama, selection remains the larger term late in training (\cref{app:drift}).

\textbf{Explosions are selection.} Rising entropy has one signature across our runs: it enters through $S$. This holds for Clip-Higher without TIS, for the total-entropy target (H-target), under which non-ASCII responses grow to \entHGarbled\% of the tokens, and for each of the \explN\ excursions above one nat of WISE-W and of a soft-penalty variant, where $S$ accounts for the whole rise (\cref{fig:ledger}c, \cref{sec:method}, \cref{app:soft}). An explosion is a shift of the policy towards high-entropy, often degenerate responses, and a within-state signal does not register it.

\emph{Implication (R2, R3).} Control $W$, where the methods act and the late collapse lives; watch $S$, where instability enters.

\subsection{What sets the direction of selection}
\label{sec:law}

\Cref{prop:selection} predicts the direction of a single step's $S$ from the measured log-probability changes $g$, and it has the right sign on every step where $S$ is significant (\stepLaw\ steps for GRPO and Clip-Higher, \cref{fig:ledger}d). The reward alone, through the arm limit, predicts the sign on only about half of these steps, because a response's log-probability moves with the whole update, which comes mostly from other prompts and momentum (\cref{sec:spill}). Over 50-step windows the reward covariance recovers the sign of $S$ in 44 of 51 significant windows: the reward sets the direction of selection as it accumulates over many steps. The selection term is a property of the trajectory, and WISE therefore obtains it from the ledger identity.
\section{WISE: From Ledger to Controller}
\label{sec:method}

The three findings give three design rules.
\begin{itemize}
\item \textbf{R1: let the early selection run.} It mostly prunes degenerate responses (\cref{sec:early}).
\item \textbf{R2: control the within-state term, measured directly.} It is where entropy control acts and where the late collapse lives, and it is a quantity of the whole network (\cref{sec:spill,sec:methods}).
\item \textbf{R3: gate on the selection term.} It is where explosions enter (\cref{sec:methods}).
\end{itemize}
Adaptive bonuses with a total-entropy target \citep{he2025skywork,zhang2025aer} couple the two entries and conflict with R1 and R3. WISE (\cref{alg:wise}) implements each rule with one mechanism.

\begin{algorithm}[t]
\caption{WISE, wrapped around one training step $t$}
\label{alg:wise}
\begin{algorithmic}[1]
\STATE {\bfseries Input:} batch $B_t$ sampled from $\pi_{\theta_t}$; coefficient $\alpha_t$
\STATE $\theta_{t+1}\leftarrow$ update on $B_t$ with loss $\mathcal L_{\mathrm{PG}}-\alpha_t\Ent(\theta,B_t)$
\STATE $W_t\leftarrow\Ent(\theta_{t+1},B_t)-\Ent(\theta_t,B_t)$ \hfill$\triangleright$ one forward pass
\STATE $S^{\mathrm{cum}}_t\leftarrow\bar\Ent_t-\Ent_{\mathrm{ref}}-\sum_{\tau\le t}W_\tau$ \hfill$\triangleright$ ledger identity
\IF{$S^{\mathrm{cum}}_t>\delta$}
\STATE $\alpha_{t+1}\leftarrow\alpha_t/2$ \hfill$\triangleright$ selection gate (R3)
\ELSE
\STATE $\alpha_{t+1}\leftarrow\mathrm{clip}\big(\alpha_t+\eta\,(W^\ast-W_t),\,0,\,\alpha_{\max}\big)$ \hfill$\triangleright$ R2
\ENDIF
\end{algorithmic}
\end{algorithm}

\textbf{Within-state control (WISE-W).} We add an entropy bonus $-\alpha_t\,\Ent$ to the policy loss and steer $\alpha_t$ by the within-state change of each step. After the update of step $t$, a second forward pass of the updated policy on the same batch gives the batch entropy after the update, and $W_t$ is its difference to the entropy before the update: the ledger's $W$ on the states of the batch, at the cost of one forward pass. The coefficient follows an integral rule (line 8) with target $W^\ast=0$ (no net sharpening), $\eta=0.15$ and $\alpha_{\max}=0.01$ in every run. A single $W_t$ is small against its measurement noise, and the rule accumulates it over steps. The target constrains only $W$, so the early selection proceeds as in GRPO (R1).

\textbf{Selection gate.} The ledger identity applied to the training batches gives the cumulative selection $S^{\mathrm{cum}}_t$ since the controller started (line 4), where $\bar\Ent_t$ is an exponential moving average of the batch entropy and $\Ent_{\mathrm{ref}}$ its level at the start.{} Trained from the base model, WISE sets $\Ent_{\mathrm{ref}}$ at step 100, after the early selection that R1 lets run.{} While $S^{\mathrm{cum}}_t$ exceeds a dead zone $\delta=0.02$ nats, about twice the noise of the average, the $W$ term is switched off and $\alpha$ is halved at every step; otherwise WISE-W applies. With $W$ held near zero, the gate keeps the entropy from rising above its starting level and acts only when the rise comes from selection.

\begin{table*}[t]
\centering
\caption{\textbf{WISE-W leads in avg@16 and greedy at step 500 and keeps the most valid entropy.} Qwen2.5-Math-1.5B with TIS (\%; three-seed mean, [min, max] of the average). $\Ent_{\mathrm{valid}}$: probe entropy (nats) of responses neither truncated nor non-ASCII. Bold/underlined: best/second best three-seed method. $^\dagger$paired bootstrap $p<0.05$. $^\ddagger$mean over 64 samples. $^\ast$one seed. Oat-Zero-1.5B: \citet{liu2025understanding}.}
\label{tab:main}
\begin{adjustbox}{max width=\textwidth}
\begin{tabular}{lccccccccc}
\toprule
 & \multicolumn{6}{c}{avg@16} & & & \\
\cmidrule(lr){2-7}
method & AIME24 & AMC & MATH500 & Minerva & Olympiad & avg & greedy & pass@64 & $\Ent_{\mathrm{valid}}$ \\
\midrule
Qwen2.5-Math-1.5B (base)$^\ddagger$ & 6.5 & 27.6 & 32.1 & 11.0 & 21.4 & 19.7 & 24.2 & 69.1 & -- \\
Oat-Zero-1.5B (public) & 18.3 & 49.0 & 74.4 & 26.0 & 36.7 & 40.9 & 41.3 & 73.0 & -- \\
\midrule
GRPO+TIS & 15.0 & \textbf{52.4} & 75.3 & 26.7 & 37.9 & 41.5 {\scriptsize[41.1, 42.0]} & 41.8 & 71.9 & 0.04 \\
KL-Cov & 15.8 & \underline{52.3} & 75.3 & 27.1 & 37.7 & 41.7 {\scriptsize[41.2, 42.2]} & 42.3 & \underline{74.4} & 0.28 \\
Clip-Cov & \underline{17.2} & 51.0 & \underline{76.3} & 27.6 & \textbf{38.9} & \underline{42.2 {\scriptsize[42.0, 42.3]}} & 42.0 & 73.9 & 0.18 \\
SCOPE-RL & 14.7 & 49.5 & 76.0 & \textbf{28.0} & 38.7 & 41.4 {\scriptsize[41.0, 41.9]} & \underline{43.0} & \textbf{74.7} & 0.20 \\
H-target$^\ast$ & 16.9 & 54.3 & 75.3 & 26.7 & 38.1 & 42.3 & 41.6 & -- & 0.23 \\
\rowcolor{oursrow} \textbf{WISE-W (ours)} & \textbf{17.3} & 51.2 & \textbf{76.4} & \underline{27.7} & \underline{38.8} & \textbf{42.3 {\scriptsize[41.5, 42.9]}} & \textbf{43.3} & 74.0 & 0.36 \\
\midrule
$\Delta$ WISE-W $-$ GRPO & +2.3 & $-$1.2 & +1.1 & +1.0 & +0.8 & +0.8$^\dagger$ & +1.5 & +2.0 & +0.31 \\
\bottomrule
\end{tabular}
\end{adjustbox}
\end{table*}

\begin{figure*}[t]
\centering
\includegraphics[width=\textwidth]{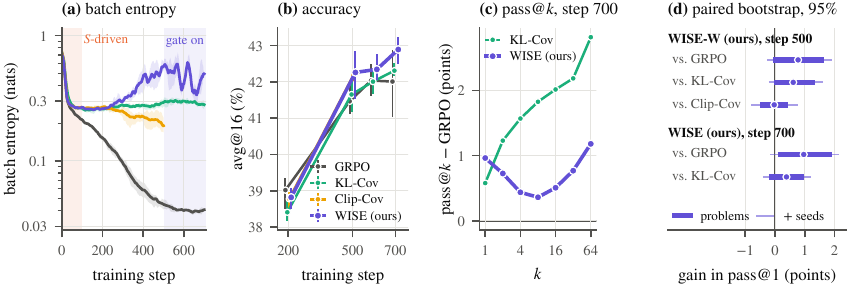}
\caption{\textbf{With the selection gate, WISE stays bounded and keeps the highest avg@16 to step 700.} Qwen2.5-Math-1.5B with TIS, three seeds each (mean; band or bar: seed range). WISE is WISE-W up to step 500 and gated after it. (a) Batch entropy, 10-step trailing mean. (b) avg@16. (c) pass@$k$ minus GRPO's at step 700 (step 500: \cref{fig:passkabs}). (d) Difference in pass@1 over 64 samples, 95\% paired-bootstrap intervals over problems (thick) and problems and seeds (thin).}
\label{fig:dynamics}
\end{figure*}

\subsection{Within-state control improves accuracy and keeps useful entropy}

At step 500, WISE-W has the highest avg@16 and greedy averages of the three-seed methods (\cref{tab:main}): \avgFiveEntW\ avg@16, against \avgFiveGrpo\ for GRPO. Over 64 samples per problem its lead over GRPO and KL-Cov is significant in the one-sided paired bootstrap over problems ($p<0.05$), and it is level with Clip-Cov (\cref{fig:dynamics}d). All entropy methods exceed GRPO at every $k$ (\cref{fig:passkabs}).{} SCOPE-RL stays below WISE-W in avg@16 and greedy (\avgFiveScope\ and \greedyFiveScope), with a slightly higher pass@64.
The controller does what the ledger prescribes. Over steps 100--500 it holds the within-state sharpening to about a tenth of GRPO's, while the early $S$ stays within the noise of the baselines (\cref{fig:ledger}c, \cref{tab:long}). The entropy it preserves is useful entropy: on valid responses, which excludes truncated and non-ASCII ones \citep{fu2026vepo}, WISE-W keeps the most entropy of all methods at step 500 (\cref{tab:main}), \effValidEntW\ nats against \effValidGrpo\ for GRPO. The total-entropy target shows what R1 avoids: H-target works against the early selection and keeps less entropy on valid responses than KL-Cov, at the same avg@16 and a lower greedy score.

\subsection{The selection gate makes within-state control stable}

WISE-W's entropy rises after step 200, and the ledger places the rise in $S$ (\cref{fig:ledger}c), together with a growing share of non-ASCII responses. Continued without the gate, WISE-W explodes in every seed (\cref{fig:main}c, \cref{fig:controller}). The explosion has two stages. First $S$ carries the whole rise to one nat while $\alpha$ is still below its cap; then the policy sharpens on the degenerate responses, $W$ turns negative, and the controller pushes $\alpha$ to its cap. A controller that sees only $W$ misses the first stage and amplifies the second.

With the gate, no seed explodes: the batch entropy stays below \entWStwoMaxH\ nats up to step 700, and the gate is active on about a third of the steps (\cref{fig:dynamics}a, \cref{tab:cont}). At step 700 WISE has the highest avg@16 of the methods continued over the same 200 steps, \avgSevenGated\ against \avgSevenGrpo\ for GRPO, and leads GRPO in mean accuracy over 64 samples ($p<0.05$ over problems and over problems and seeds). WISE has the higher pass@1, KL-Cov the higher pass@$k$ for $k\ge2$ (\cref{fig:dynamics}c){} and Clip-Cov the higher pass@64.{} Trained from step 0, WISE reaches \avgSevenScratch\ avg@16 at step 700 with a batch entropy below \scratchMaxH\ nats after step 100 (\cref{tab:cont}).\section{Discussion}
\label{sec:discussion}

\textbf{Reading the entropy curve.} An early fall records the policy choosing among behaviours it already had. A late fall under stable training records sharpening at fixed states, carried by the shared network. Every rise we measured records a shift towards high-entropy responses.

\textbf{Account first, then control.} WISE is one instance of a general recipe: measure the entries of the ledger, then act on each entry with the mechanism that addresses it. The window ledger needs only checkpoints and rollouts and its online version one forward pass per step, so the recipe applies to any policy-optimization method. The online signals of WISE also serve as a monitor: a drop in $W$ marks sharpening, a drop in $S$ a choice among existing behaviours, and a rise in $S$ the first stage of every explosion we observed.

\textbf{Limitations.} The experiments cover models of 1.5B to 7B parameters on mathematical reasoning, with one seed per method at 7B and in the per-step ledger. The per-step ledger measures the trainer's weights, on which $W$ is 1.4 times larger than on the weights that sample the rollouts. The gate bounds the entropy{} while selection towards non-ASCII responses continues (\entWStwoGarbled\% of the tokens at step 700). The composition part of selection reflects sampling at $T=1$.

\section{Conclusion}

The entropy ledger shows where entropy goes in RLVR: early collapse is selection, within-state sharpening is carried by the shared network, and explosions enter through selection. Each answer is a design rule of WISE, which reaches the best avg@16 of the compared methods without exploding. The split is not specific to entropy: any statistic averaged over the policy's own rollouts separates in the same way into what the policy learns at a state and which states it visits. Entropy is best accounted for per entry.

\section*{Impact Statement}
This paper measures how reinforcement learning changes the output distribution of language models trained on mathematical problems, and uses the measurement to control the entropy of the policy during training. Better measurements of entropy can help practitioners keep the diversity of model outputs and detect training instabilities earlier. We see no societal consequence specific to this work beyond those of RL fine-tuning of language models in general.

\newpage
\appendix
\onecolumn
\raggedbottom
\section{Derivations}
\label{app:derivations}

\textbf{\Cref{prop:exact}.} Add and subtract $\Ent(\theta',\rho_\theta)$. The identity holds for any $\theta,\theta'$ and any aggregation of token entropies; we use the token-mean of the training logs.

\textbf{Composition and within-category selection.} Let $n_c(\rho)$ and $E_c(\theta,\rho)$ be the expected number of tokens and the expected entropy sum of responses of category $c$ under $\rho$, so that $w_c(\rho)=n_c(\rho)/\sum_{c'}n_{c'}(\rho)$, $h_c(\theta,\rho)=E_c(\theta,\rho)/n_c(\rho)$ and $\Ent(\theta,\rho)=\sum_cw_c(\rho)h_c(\theta,\rho)$. Then
\begin{align*}
S&=\sum_cw_c(\rho_{\theta'})h_c(\theta',\rho_{\theta'})-\sum_cw_c(\rho_\theta)h_c(\theta',\rho_\theta)\\
&=\sum_c\big(w_c(\rho_{\theta'})-w_c(\rho_\theta)\big)h_c(\theta',\rho_\theta)+\sum_cw_c(\rho_{\theta'})\big(h_c(\theta',\rho_{\theta'})-h_c(\theta',\rho_\theta)\big).
\end{align*}
Categories absent under one of the two distributions contribute only to the first sum.

\textbf{\Cref{prop:spill}.} For a softmax at state $s'$ with logits $z$, a logit change $\delta z$ changes the entropy by $\Delta H=-\Cov_{a\sim p}(\log p_a,\delta z_a)+O(\|\delta z\|^2)$ \citep[Lemma 1]{cui2025entropy}. The logits move by $\delta z_{s'}=J_{s'}\Delta\theta$ to first order, and $\Delta\theta$ is a sum of group contributions, which gives the split into self, spillover and history terms. For a policy-gradient step on the sampled token $k_s$ at state $s$, $\Delta\theta=\eta A_sJ_s^\top(e_{k_s}-p_s)$, so $\delta z_{s'}=\eta A_sK(s',s)(e_{k_s}-p_s)$. With $s'=s$ and $K=I$,
\[
\Cov_{a\sim p}\big(\log p_a,(e_k-p)_a\big)=p_k(\log p_k+H)-\sum_ap_a^2(\log p_a+H)=S_k-\E_{i\sim p}[S_i],
\]
the one-token result of \citet{wang2026entropy} and \citet{zhang2026polarity}. Averaging over $k\sim p$ with advantages centred under the policy gives $\E_k[\delta z_a]=\eta p_aA_a$ and hence the vanilla policy-gradient law $\Delta H\approx-\eta\Cov(\log p,pA)$ of \citet{cui2025entropy}.

\textbf{\Cref{prop:selection}.} Write $e=e_{\theta'}$, $n=|y|$ and $\bar{\Ent}=\Ent(\theta',\rho_\theta)$, so that $\E_{\rho_\theta}[\tilde e]=0$ for $\tilde e=e-\bar{\Ent}n$. Then $S=\E_{\rho_{\theta'}}[e]/\E_{\rho_{\theta'}}[n]-\bar{\Ent}=\E_{\rho_{\theta'}}[\tilde e]/\E_{\rho_{\theta'}}[n]$. The prompt distribution does not change, and $\pi_{\theta'}(y\mid x)=\pi_\theta(y\mid x)\,(1+g(x,y))+O(\|\Delta\theta\|^2)$ with $\E_{y\sim\pi_\theta}[g]=0$ for every $x$. Hence $\E_{\rho_{\theta'}}[\tilde e]=\E_x\Cov_y(\tilde e,g)+O(\|\Delta\theta\|^2)$, and replacing $\E_{\rho_{\theta'}}[n]$ by $\E_{\rho_\theta}[n]$ changes the result only at second order.

\section{Experimental Details}
\label{app:details}

\begin{table}[H]
\centering
\caption{Training configuration. The rows above GRPO are shared by all runs; the rows from GRPO on list the settings that differ.}
\small
\begin{tabular}{lp{0.72\linewidth}}
\toprule
setting & value \\
\midrule
framework & verl (FSDP actor, vLLM rollouts); GPUs as listed under Runs below \\
prompts $\times$ responses per step & $256\times8$ \\
updates per step & 4 (mini-batches of 64 prompts) \\
optimizer & AdamW, learning rate $10^{-6}$ constant, no warm-up, gradient clipping 1.0 \\
lengths & prompt 1024, response 3072 tokens \\
sampling & temperature 1.0, top-$p$ 1.0 \\
loss & token-mean; no KL penalty; no entropy bonus except in the controllers below \\
steps & 200 or 500 (continuations to 700); validation every 25 steps (500 held-out prompts, $T=0.6$, mean@4); checkpoints every 50 (ledger runs) or 100 (method runs) \\
GRPO & clipping $\epsilon_{\mathrm{low}}=\epsilon_{\mathrm{high}}=0.2$ \\
Clip-Higher & $\epsilon_{\mathrm{high}}=0.28$ \\
DAPO & $\epsilon_{\mathrm{high}}=0.28$; dynamic sampling (drop all-correct and all-wrong groups); overlong penalty over the last 512 tokens \\
KL-Cov & $k=2\times10^{-3}$, $\beta=1$ \\
Clip-Cov & $r=2\times10^{-4}$, covariance bounds $[1,5]$ \\
TIS & token-level truncated importance weight $\min(\pi_{\mathrm{old}}/\pi_{\mathrm{rollout}},2)$ \\
WISE-W & entropy bonus $-\alpha\Ent$; $\alpha\leftarrow\mathrm{clip}(\alpha+0.15\,(0-W_t),0,0.01)$, $\alpha_0=0$; $W_t$ from one extra forward pass per step \\
WISE & $S^{\mathrm{cum}}$ with EMA factor 0.9 and $\Ent_{\mathrm{ref}}$ from 20 steps{} (from the base model: $\Ent_{\mathrm{ref}}$ at step 100); while $S^{\mathrm{cum}}>0.02$: no $W$ term, $\alpha\leftarrow\alpha/2$ \\
WISE-soft & $\alpha\leftarrow\mathrm{clip}(\alpha+0.15\,(0-W_t)-1.5\times10^{-3}\max(0,S^{\mathrm{cum}}-0.02),0,0.01)$ \\
H-target & $\alpha\leftarrow\mathrm{clip}(\alpha+5\times10^{-4}(0.35-\Ent_t),0,0.01)$ on the batch entropy $\Ent_t$ \\
SCOPE-RL & $T=\mathrm{clip}(1+0.5-\Ent_{t-1},0.8,1.2)$ from the batch entropy of the previous step; the number of resampled prompts follows the previous accuracy; up to 32 correct responses at temperature $T$ replace the first rows of the batch with advantage 1 and TIS weight 1 \\ Qwen2.5-Math-7B & as Qwen2.5-Math-1.5B; optimizer states offloaded to the CPU \\
seed & 0, 1, 2 (three-seed runs), 0 (single-seed runs); controls data order and rollout sampling \\
\bottomrule
\end{tabular}
\end{table}

\textbf{Runs.} Every comparison between methods is evaluated on one GPU type. \emph{Ledger runs}: GRPO, Clip-Higher, KL-Cov and Clip-Cov without TIS, three seeds, 200 steps, one A100 each, probed every 50 steps; seed 0 of each continued to step 500. \emph{Method runs}: GRPO, KL-Cov, Clip-Cov{} and WISE-W with TIS{} (SCOPE-RL likewise, trained on one B200 each and evaluated on A100), three seeds, 500 steps, one A100 each, plus H-target (one seed), probed every 100 steps and evaluated at steps 200 and 500, with continuations to step 700{} and WISE trained from step 0 to step 700 (one B200 each, evaluated on A100). \emph{7B}: GRPO{} and KL-Cov{} with TIS on Qwen2.5-Math-7B, one seed, 500 steps, two B200 each. \emph{Llama}: GRPO with TIS, three seeds, 500 steps, two B200 each, probed every 50 steps. \emph{Per-step ledger}: GRPO and Clip-Higher, one seed, 300 steps, one B200 each, measured at every tenth step. \emph{Controls} (seed 0): GRPO with a checkpoint every 5 steps, GRPO with an fp32 rollout engine for 100 steps, and the probe of six runs on the fp32 master weights. The system prompt asks the model to reason step by step and to put the final answer in \verb|\boxed{}|. Probing one checkpoint pair costs one sampling run per checkpoint and two teacher-forced passes, about 15 GPU-minutes for the 1.5B model.

\textbf{Evaluation.} avg@16 uses temperature 0.6 and top-$p$ 0.95, and all evaluations allow at most 3000 new tokens. The paired bootstrap uses 10{,}000 resamples.

\textbf{Probe.} The probe set is a fixed random subset of 512 training prompts (seed 0). The probe samples match the training batches: in single-seed GRPO their entropy is 0.237, 0.059 and 0.030 at steps 50, 300 and 500, against 0.241, 0.061 and 0.031 in the training log. Responses are sampled with vLLM using a seed derived from the checkpoint step. This does not make them reproducible: on the same GPU type the base model's probe had an entropy of 0.683 in 7 of the 12 Qwen runs and 0.673, 0.686, 0.721, 0.726 or 0.728 in the others, and the first window of each run carries this noise.

\textbf{Numerical precision.} Checkpoints are rounded to bf16 for the probe, the precision in which the rollout engine holds its weights during training (the trainer keeps fp32 master weights); teacher forcing runs the model in bf16 with FlashAttention and computes the log-softmax of the language-model head in fp32 over the response positions. All window values of $W$ and $S$ therefore describe the rounded policy, the one that produces the rollouts. Rounding is coarse compared with the parameter change at a learning rate of $10^{-6}$. Both base models are stored in bf16, so a weight stays at its base value until its change exceeds half a unit in the last place. After 200 steps of GRPO on Qwen2.5-Math-1.5B (seeds 0 and 1), every master weight has changed, but only 19\% of the rounded weights differ from the base, mostly weights below 0.01 in magnitude; the rounded change has cosine 0.60 with the master change, and its projection on the master change is 0.47 of that change. Over one step on Qwen2.5-0.5B (one seed, steps 1--3), 97\% of the weights that change keep the same rounded value, the cosine is about 0.2, and $W$ of the rounded policy is 4.4--5.3 times smaller than $W$ of the master weights on the same rollouts. We measured the split of the master policy directly on steps 0--200 of six runs (GRPO seeds 0--2 and seed 0 of KL-Cov, Clip-Higher and Clip-Cov): the base model and the fp32 master weights of step 200 are sampled with vLLM in fp32 on the probe prompts and teacher-forced in fp32. $W$ of the master policy is 1.41--1.46 times $W$ of the rounded policy in every run, while fp32 arithmetic with the rounded weights changes $W$ by at most 3\%; $S$ is unchanged (ratio 0.93--1.06, every 95\% interval contains 1). The share of $S$ over steps 0--200 falls from 83--84\% to 78--79\% for GRPO and from 88--92\% to 83--89\% for the other methods, and the methods keep their order in $W$. Over the first few steps the two policies can differ much more: on the 0.5B validation run the sampled entropy of the master policy fell from 2.94 to 1.88 nats in three steps and its reward rose from 0.7\% to 2.2\%, while the rounded policy went from 3.00 to 2.83 nats and from 0.8\% to 1.0\%. The per-step ledger uses fp32 parameters, so its terms describe the master policy.

\textbf{Categories and bootstrap.} A response is \emph{truncated} if it reaches 3072 tokens, \emph{non-ASCII} if more than 10\% of its decoded characters are non-ASCII, and \emph{normal} otherwise. The bootstrap resamples the 512 prompts with replacement 1000 times and recomputes every term with the same resampled prompts for both checkpoints.

\textbf{Resumed runs.} Single-seed runs were paused and resumed from their last checkpoint several times to free GPUs, and vLLM occasionally failed with an out-of-memory error while restoring its weights between steps on A800 GPUs (once each for Clip-Higher and Llama). Steps after the last checkpoint were discarded and retrained. Clip-Cov trained steps 1--250 on H200 and 251--500 on A800 GPUs.

\section{Per-Step Ledger: Validation}
\label{app:stepledger}

The replay follows the trainer's mixed precision (bf16 parameters, fp32 AdamW); the inner products of \cref{prop:spill} and $W$ are computed in fp32 on the master weights. Anchor responses come from 16 prompts of the batch, half of them with reward variance, weighted back to the composition of the batch. For the selection term of one step we sample held-out responses from the master weights and weight them by the ratio of the two policies, adding back the per-token KL divergence that the log-ratio of a whole response loses at second order.

Three numerical checks on Qwen2.5-0.5B (GRPO, one seed, steps 1--3, reward about 1\%) fixed the method before the runs on Qwen2.5-Math-1.5B. (1) The first-order terms reconstruct $W$ of the fp32 master weights within 20\% on every step (2--3\% over the sum). (2) The replay matches the real update within micro-batch noise once its gradients follow the trainer's FSDP mixed precision (bf16 parameters, fp32 optimizer); with fp32 parameters under autocast it was off by 2--6 times that noise. (3) Plain importance weights do not estimate the selection term of one step: the log-ratio of a whole response has a second-order drift of $-\mathrm{KL}$, 0.4--2.3 nats here, and the held-out rollouts must come from the fp32 master weights between which the ratio is taken. With master rollouts and the per-token KL added back, the mean log-ratio is within 0.1 nats of zero, the mean weight is 0.93--1.32, and both the importance-weighted estimate and the first-order law agree in sign with the sampled single-step $S$ of the master policy ($-0.36$, $-0.43$, $-0.25$, each significant). On Qwen2.5-Math-1.5B the replay of one step needs about 80 GB and runs on one B200; the mean importance weight is 0.97--1.01 on every measured step.

\section{Additional Tables and Figures}
\label{app:intervals}

\begin{table}[H]
\centering
\caption{Three-seed ledger of the first 200 steps (nats; sums over 50-step windows; mean [min, max] over seeds). Shares are of the drop in steps 0--100; ``response mean'' weights every response equally instead of every token. Qwen without TIS, Llama with TIS.}
\label{tab:seeds}
\begin{adjustbox}{max width=\textwidth}
\begin{tabular}{lcccccccc}
\toprule
 & \multicolumn{5}{c}{steps 0--100} & \multicolumn{2}{c}{steps 100--200} & \\
\cmidrule(lr){2-6}\cmidrule(lr){7-8}
run & $W$ & $S$ & $S/\Delta\Ent$ & $\Swithin/\Delta\Ent$ & $S/\Delta\Ent$ (response mean) & $W$ & $S$ & $\Ent_{200}$ \\
\midrule
GRPO & $-$0.041 [$-$0.043, $-$0.040] & $-$0.447 [$-$0.450, $-$0.445] & 91--92\% & 60\% & 90\% & $-$0.036 [$-$0.039, $-$0.034] & $-$0.030 [$-$0.032, $-$0.027] & 0.127--0.134 \\
Clip-Higher & $-$0.037 [$-$0.038, $-$0.034] & $-$0.461 [$-$0.488, $-$0.442] & 92--93\% & 60--63\% & 90--91\% & $-$0.019 [$-$0.021, $-$0.017] & $-$0.021 [$-$0.021, $-$0.020] & 0.153--0.167 \\
KL-Cov & $-$0.026 [$-$0.026, $-$0.025] & $-$0.449 [$-$0.475, $-$0.435] & 94--95\% & 59--60\% & 92--93\% & $-$0.015 [$-$0.018, $-$0.014] & $-$0.025 [$-$0.027, $-$0.024] & 0.179--0.182 \\
Clip-Cov & $-$0.022 [$-$0.022, $-$0.021] & $-$0.437 [$-$0.473, $-$0.414] & 95--96\% & 59--62\% & 92--93\% & $-$0.001 [$-$0.003, 0.000] & $-$0.003 [$-$0.005, $-$0.002] & 0.229--0.234 \\
Llama GRPO & $-$0.161 [$-$0.174, $-$0.149] & $-$4.116 [$-$4.303, $-$3.991] & 96\% & 33--39\% & 87--89\% & $-$0.081 [$-$0.095, $-$0.064] & $-$0.186 [$-$0.331, $-$0.074] & 0.351--0.581 \\
\bottomrule
\end{tabular}
\end{adjustbox}
\end{table}

\begin{table}[H]
\centering
\caption{Ledger of a GRPO rerun (no TIS, one A100, seed 0) over steps 0--100 for four window lengths (nats; $\Delta\Ent=-0.485$ on the same samples). Terms are sums over the windows; ``sign'': windows where the sign of $S$ matches the within-prompt covariance of excess entropy and reward, out of the windows where $S$ is significant.}
\label{tab:windows}
\small
\begin{tabular}{rrrrrrrr}
\toprule
window & $W$ & $S$ & $S/\Delta\Ent$ & $\Scomp$ & $\Swithin$ & $\Swithin/\Delta\Ent$ & sign \\
\midrule
5 & $-$0.032 & $-$0.453 & 93\% & $-$0.147 & $-$0.306 & 63\% & 8/8 \\
10 & $-$0.033 & $-$0.452 & 93\% & $-$0.153 & $-$0.299 & 62\% & 6/6 \\
25 & $-$0.035 & $-$0.450 & 93\% & $-$0.151 & $-$0.299 & 62\% & 4/4 \\
50 & $-$0.041 & $-$0.445 & 92\% & $-$0.155 & $-$0.290 & 60\% & 2/2 \\
\bottomrule
\end{tabular}
\end{table}

With 5-step windows, $W$ is $-0.032$ against $-0.041$ with 50-step windows. Part of this difference may come from rounding: the probe uses the bf16 weights, which hide much of the change of the fp32 master weights at this learning rate (\cref{app:details}). With 5-step windows, the share of $S$ is 98\% in steps 0--20, 88\% in steps 20--50 and 61\% in steps 50--100.

\begin{figure}[H]
\centering
\includegraphics[width=\textwidth]{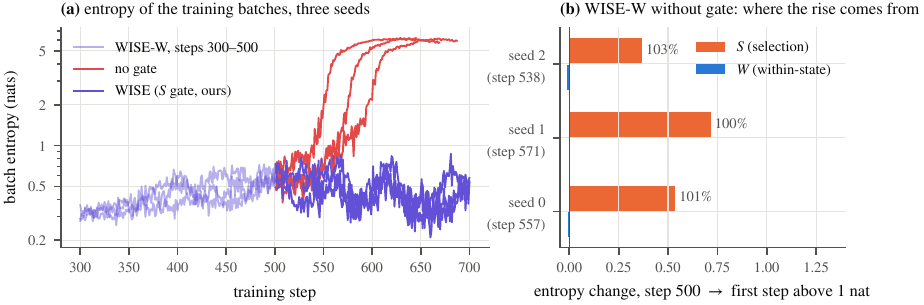}
\caption{Continuing WISE-W from step 500. (a) Batch entropy without the gate (red) and with the selection gate (WISE, blue), three seeds each. (b) For the runs without the gate, the change of the batch entropy from step 500 to the first step above one nat, split by the online ledger: $W$ is the sum of the measured per-step within-state changes, $S$ the rest; percentages are the share of $S$.}
\label{fig:controller}
\end{figure}

\begin{table}[H]
\centering
\caption{Per-step ledger (one seed per method; 30 steps measured every 10 steps over 300; fp32 master weights). Shares are of $\sum W$; ``other-response'' joins other prompts and the other responses of the same prompt. ``Per response'' rows compare the size of the effect of one response's update on the states of a response: its own update ($\Tself$) and one other response of the same prompt (the within-prompt part of $\Tspill$ divided by 7), each against one response of another prompt (the rest divided by 2040); median over the steps, whose signs vary. Sign rows count the steps whose importance-weighted $S$ has a 95\% interval excluding 0.}
\label{tab:step}
\small
\begin{tabular}{lrr}
\toprule
 & GRPO & Clip-Higher \\
\midrule
closure: steps within 20\% & 30/30 & 30/30 \\
closure: error of the sum & 0.4\% & 1.0\% \\
$\sum W$ (nats) & $-$0.0175 & $-$0.0210 \\
self share of $W$ & $-$0.5\% & $-$1.2\% \\
other-response share & 22.3\% & 52.9\% \\
history (momentum) share & 77.8\% & 49.3\% \\
per response: self / other prompt & 37 & 21 \\
per response: same / other prompt & 11 & 12 \\
$W$ held-out / $W$ trained & 0.91 & 0.89 \\
law sign = $S$ sign (significant) & 11/11 & 17/17 \\
reward-cov.\ sign = $S$ sign & 5/11 & 10/17 \\
\bottomrule
\end{tabular}
\end{table}

\begin{table}[H]
\centering
\caption{Qwen2.5-Math-7B with TIS, one seed per method, public protocol as in \cref{tab:main}; every model, including the public checkpoints, is evaluated on B200. $S/\Delta\Ent$: share of selection in the drop of the probe entropy over steps 0--100.}
\label{tab:7b}
\small
\begin{tabular}{lccccc}
\toprule
method & greedy, 200 & avg@16, 200 & greedy, 500 & avg@16, 500 & $S/\Delta\Ent$, 0--100 \\
\midrule
Qwen2.5-Math-7B (base) & -- & -- & 26.9 & 24.1 & -- \\
Oat-Zero-7B (public) & -- & -- & 51.6 & 49.5 & -- \\
\midrule
GRPO+TIS & 50.0 & 49.1 & 52.1 & 51.1 & 81\% \\
KL-Cov & 50.5 & 50.2 & 55.6 & 53.5 & 99\% \\
\bottomrule
\end{tabular}
\end{table}

\begin{table}[H]
\centering
\caption{Ledger over 500 steps (nats; sums over windows; mean over seeds, range of $S/\Delta\Ent$ and of the probe entropy $\Ent_{500}$ at step 500). Method runs with TIS are probed every 100 steps, the other runs every 50. WISE-W is our controller without its gate (\cref{sec:method}) and H-target a controller with a total-entropy target. Per-seed ranges in \cref{tab:longfull}.}
\label{tab:long}
\begin{adjustbox}{max width=\textwidth}
\begin{tabular}{lcrrrrrrrc}
\toprule
 & & \multicolumn{3}{c}{steps 0--100} & \multicolumn{2}{c}{100--200} & \multicolumn{2}{c}{200--500} & \\
\cmidrule(lr){3-5}\cmidrule(lr){6-7}\cmidrule(lr){8-9}
run & seeds & $W$ & $S$ & $S/\Delta\Ent$ & $W$ & $S$ & $W$ & $S$ & $\Ent_{500}$ \\
\midrule
\multicolumn{10}{l}{\textit{Qwen2.5-Math-1.5B, with TIS}} \\
GRPO+TIS & 3 & $-$0.039 & $-$0.431 & 91--92\% & $-$0.031 & $-$0.028 & $-$0.083 & $-$0.022 & 0.04--0.05 \\
KL-Cov+TIS & 3 & $-$0.015 & $-$0.426 & 96--97\% & 0.003 & 0.000 & 0.000 & 0.027 & 0.27--0.30 \\
\rowcolor{oursrow} WISE-W (ours) & 3 & $-$0.014 & $-$0.409 & 96--97\% & $-$0.003 & 0.001 & $-$0.006 & 0.304 & 0.51--0.59 \\
H-target & 1 & 0.003 & $-$0.340 & 101\% & $-$0.024 & $-$0.032 & $-$0.030 & 0.450 & 0.70 \\
\midrule
\multicolumn{10}{l}{\textit{Qwen2.5-Math-1.5B, without TIS (seed 0)}} \\
GRPO & 1 & $-$0.040 & $-$0.445 & 92\% & $-$0.039 & $-$0.032 & 0.049 & $-$0.094 & 0.08 \\
Clip-Higher & 1 & $-$0.037 & $-$0.488 & 93\% & $-$0.017 & $-$0.020 & 0.185 & 0.607 & 0.96 \\
KL-Cov & 1 & $-$0.026 & $-$0.437 & 94\% & $-$0.015 & $-$0.024 & $-$0.025 & $-$0.010 & 0.15 \\
Clip-Cov & 1 & $-$0.021 & $-$0.424 & 95\% & 0.000 & $-$0.005 & $-$0.132 & $-$0.029 & 0.07 \\
\midrule
\multicolumn{10}{l}{\textit{Llama-3.2-3B-Instruct, with TIS}} \\
Llama GRPO+TIS & 3 & $-$0.161 & $-$4.116 & 96\% & $-$0.081 & $-$0.186 & $-$0.081 & $-$0.216 & 0.12--0.15 \\
\bottomrule
\end{tabular}
\end{adjustbox}
\end{table}

\begin{table}[H]
\centering
\caption{Qwen2.5-Math-1.5B with TIS, public protocol (five-benchmark average, \%; mean [min, max] over three seeds; pass@$k$ from 64 samples at temperature 0.6). $^\ast$one seed.}
\label{tab:methodfull}
\small
\begin{tabular}{lcccccc}
\toprule
method & avg@16, 200 & avg@16, 500 & greedy, 500 & pass@16 & pass@64 & $\Ent_{\mathrm{valid}}$, 500 \\
\midrule
Qwen2.5-Math-1.5B (base) & -- & -- & 24.2 & 57.8 & 69.1 & -- \\
Oat-Zero-1.5B (public) & -- & 40.9 & 41.3 & 63.2 & 73.0 & -- \\
\midrule
GRPO+TIS & 39.0 {\scriptsize[38.5, 39.4]} & 41.5 {\scriptsize[41.1, 42.0]} & 41.8 {\scriptsize[41.5, 42.1]} & 62.8 & 71.9 & 0.04 \\
KL-Cov & 38.4 {\scriptsize[38.2, 38.8]} & 41.7 {\scriptsize[41.2, 42.2]} & 42.3 {\scriptsize[41.6, 43.1]} & 65.8 & 74.4 & 0.28 \\
Clip-Cov & 38.8 {\scriptsize[38.4, 39.0]} & 42.2 {\scriptsize[42.0, 42.3]} & 42.0 {\scriptsize[41.3, 43.1]} & 65.1 & 73.9 & 0.18 \\
SCOPE-RL & 38.5 {\scriptsize[38.4, 38.5]} & 41.4 {\scriptsize[41.0, 41.9]} & 43.0 {\scriptsize[42.6, 43.5]} & 65.7 & 74.7 & 0.20 \\
H-target$^\ast$ & 38.8 & 42.3 & 41.6 & -- & -- & 0.23 \\
\rowcolor{oursrow} \textbf{WISE-W (ours)} & 38.8 {\scriptsize[38.5, 39.1]} & 42.3 {\scriptsize[41.5, 42.9]} & 43.3 {\scriptsize[43.1, 43.6]} & 65.3 & 74.0 & 0.36 \\
\rowcolor{oursrow} \textbf{WISE (from step 0, ours)} & 39.0 {\scriptsize[38.5, 39.4]} & 42.1 {\scriptsize[42.0, 42.3]} & 40.8 {\scriptsize[40.2, 41.6]} & 64.7 & 72.7 & 0.17 \\
\bottomrule
\end{tabular}
\end{table}

\begin{table}[H]
\centering
\caption{Continuations from step 500 to 700{} and WISE trained from step 0{} (three seeds each; avg@16, greedy and pass@$k$ as in \cref{tab:main}). An explosion is a batch entropy above 1.5 nats; the runs without a gate were stopped after theirs.}
\label{tab:cont}
\small
\begin{tabular}{lcccccc}
\toprule
500$\to$700 & explosions & max $\Ent_{\mathrm{batch}}$ & avg@16, 700 & greedy, 700 & pass@1 & pass@64 \\
\midrule
GRPO+TIS & 0/3 & 0.04--0.05 & 42.0 {\scriptsize[41.0, 42.9]} & 42.7 {\scriptsize[41.6, 43.5]} & 41.9 & 70.0 \\
KL-Cov & 0/3 & 0.34--0.35 & 42.3 {\scriptsize[42.2, 42.5]} & 42.4 {\scriptsize[41.2, 44.7]} & 42.5 & 72.8 \\
WISE-W, no gate & 3/3 & 6.16--6.22 & \multicolumn{4}{c}{stopped at steps 669/687/645} \\
Clip-Cov & 0/3 & 0.17--0.26 & 42.4 {\scriptsize[42.1, 42.7]} & 42.6 {\scriptsize[41.9, 42.9]} & 42.7 & 73.4 \\
\rowcolor{oursrow} \textbf{WISE ($S$ gate, ours)} & 0/3 & 0.84--0.87 & 42.9 {\scriptsize[42.5, 43.2]} & 42.9 {\scriptsize[42.7, 43.1]} & 42.9 & 71.2 \\
\rowcolor{oursrow} \textbf{WISE (from step 0, ours)} & 0/3 & 0.27--0.30 & 42.8 {\scriptsize[42.4, 43.4]} & 43.6 {\scriptsize[42.3, 44.3]} & 42.9 & 72.0 \\
\bottomrule
\end{tabular}
\end{table}

\begin{figure}[H]
\centering
\includegraphics[width=\textwidth]{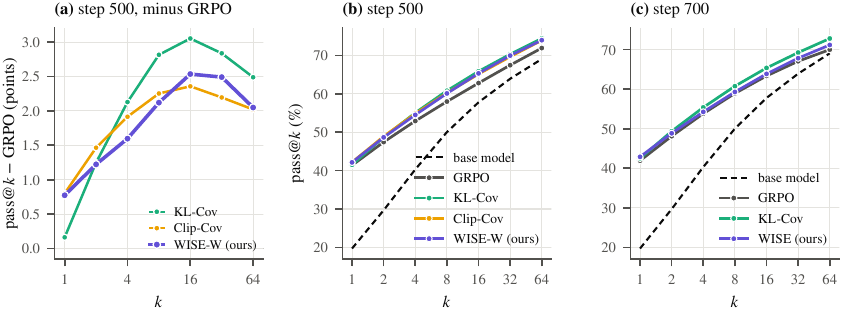}
\caption{pass@$k$ on Qwen2.5-Math-1.5B with TIS (five-benchmark average, mean over three seeds; 64 samples per problem at temperature 0.6). (a) Minus GRPO's at step 500. (b, c) Absolute curves with the base model at steps 500 and 700.}
\label{fig:passkabs}
\end{figure}

\textbf{A soft selection penalty.}\label{app:soft} WISE-soft replaces the gate by a penalty on the cumulative selection term in the update of $\alpha$ (\cref{app:details}). Continued from step 500, it explodes in \entWSexplN\ seeds; in one of them, $S=$\,\entWSoneJumpS\ against $W=$\,\entWSoneJumpW\ nats in the window 650--700. The gate of WISE, which switches the $W$ term off and halves $\alpha$, prevents the explosion in all three seeds (\cref{tab:cont}).

\begin{table}[H]
\centering
\caption{Ledger over 500 steps with per-seed ranges (nats; mean [min, max] over seeds); the runs of \cref{tab:long}.}
\label{tab:longfull}
\begin{adjustbox}{max width=\textwidth}
\begin{tabular}{lcllllllc}
\toprule
run & seeds & $W_{0-100}$ & $S_{0-100}$ & $W_{100-200}$ & $S_{100-200}$ & $W_{200-500}$ & $S_{200-500}$ & $\Ent_{500}$ \\
\midrule
GRPO+TIS & 3 & $-$0.039 [$-$0.040, $-$0.039] & $-$0.431 [$-$0.441, $-$0.426] & $-$0.031 [$-$0.037, $-$0.028] & $-$0.028 [$-$0.029, $-$0.027] & $-$0.083 [$-$0.087, $-$0.080] & $-$0.022 [$-$0.023, $-$0.021] & 0.04--0.05 \\
KL-Cov+TIS & 3 & $-$0.015 [$-$0.017, $-$0.013] & $-$0.426 [$-$0.452, $-$0.408] & 0.003 [$-$0.001, 0.005] & 0.000 [$-$0.004, 0.002] & 0.000 [$-$0.004, 0.003] & 0.027 [0.019, 0.040] & 0.27--0.30 \\
\rowcolor{oursrow} WISE-W (ours) & 3 & $-$0.014 [$-$0.016, $-$0.012] & $-$0.409 [$-$0.414, $-$0.404] & $-$0.003 [$-$0.003, $-$0.002] & 0.001 [$-$0.009, 0.017] & $-$0.006 [$-$0.008, $-$0.004] & 0.304 [0.264, 0.325] & 0.51--0.59 \\
H-target & 1 & 0.003 & $-$0.340 & $-$0.024 & $-$0.032 & $-$0.030 & 0.450 & 0.70 \\
GRPO & 1 & $-$0.040 & $-$0.445 & $-$0.039 & $-$0.032 & 0.049 & $-$0.094 & 0.08 \\
Clip-Higher & 1 & $-$0.037 & $-$0.488 & $-$0.017 & $-$0.020 & 0.185 & 0.607 & 0.96 \\
KL-Cov & 1 & $-$0.026 & $-$0.437 & $-$0.015 & $-$0.024 & $-$0.025 & $-$0.010 & 0.15 \\
Clip-Cov & 1 & $-$0.021 & $-$0.424 & 0.000 & $-$0.005 & $-$0.132 & $-$0.029 & 0.07 \\
Llama GRPO+TIS & 3 & $-$0.161 [$-$0.174, $-$0.149] & $-$4.116 [$-$4.303, $-$3.991] & $-$0.081 [$-$0.095, $-$0.064] & $-$0.186 [$-$0.331, $-$0.074] & $-$0.081 [$-$0.095, $-$0.063] & $-$0.216 [$-$0.372, $-$0.133] & 0.12--0.15 \\
\bottomrule
\end{tabular}
\end{adjustbox}
\end{table}

\section{First Single-Seed Runs}
\label{app:single}

Before the three-seed runs, we trained seed 0 of six recipes and Llama on 4$\times$H200 or 4$\times$A800 GPUs. GRPO, KL-Cov, Clip-Cov and DAPO reached step 500; GRPO+TIS, Clip-Higher and Llama were interrupted and are probed up to steps 150, 200 and 100; Clip-Cov switched from H200 to A800 at step 250. In single-seed GRPO, $W$ carries 82\% of the drop after step 200 ($-0.075$ of $-0.091$), and selection accounts for 77\% of the total drop of 0.668 over 500 steps; the three-seed method runs with TIS give 79\% for the late share (\cref{sec:late}).

\textbf{A selection signature before DAPO's collapse.} DAPO's validation accuracy falls from 0.351 at step 400 to 0.221 at step 500, as the mismatch between the rollout and training engines grows from $3\times10^{-4}$ to 0.195 (\cref{app:repro}). From step 300 on, $S$ is positive in all four windows with intervals excluding zero, so the policy moves towards higher-entropy responses. In the collapse window (450 to 500), $S=+0.025$ $[+0.020,+0.029]$ against $W=+0.013$, with non-ASCII responses returning (0.1\% to 0.8\% of the tokens) and responses shortening from 776 to 642 tokens. KL-Cov also has one window with significantly positive $S$ (400 to 450) and did not collapse, so a positive $S$ marks a shift towards high-entropy responses without predicting a collapse on its own.

\begin{figure}[H]
\centering
\includegraphics[width=0.5\textwidth]{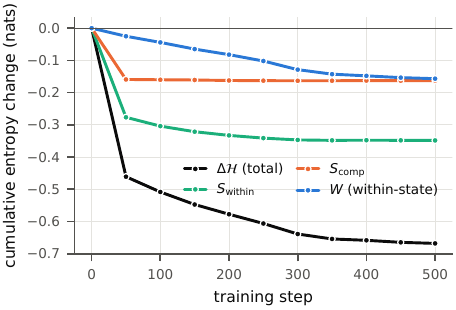}
\caption{Cumulative entropy change of single-seed GRPO on Qwen2.5-Math-1.5B split by the ledger (50-step windows). Values per window in \cref{tab:intervals}.}
\label{fig:grpo}
\end{figure}

\begin{figure}[H]
\centering
\includegraphics[width=\textwidth]{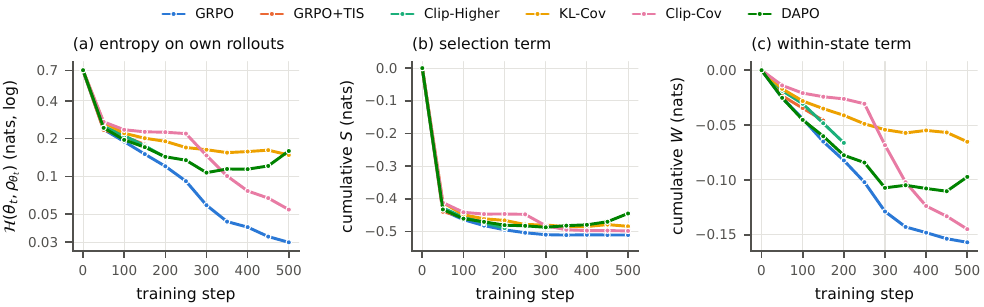}
\caption{Single-seed runs of six recipes on Qwen2.5-Math-1.5B. (a) Entropy of each checkpoint on its own probe samples. (b) Cumulative selection term. (c) Cumulative within-state term. GRPO+TIS and Clip-Higher are probed up to steps 150 and 200. Clip-Cov changed hardware at step 250.}
\label{fig:methods}
\end{figure}

\begin{table}[H]
\centering
\caption{Single-seed runs: entropy ledger by training phase (nats; sums over 50-step windows). $S/\Delta\Ent$ and $\Swithin/\Delta\Ent$ are shares of the drop in steps 0--100. $\Ent_{\mathrm{last}}$ is the entropy on the probe at the last probed checkpoint (column ``last''). ``sign'': windows where the sign of $S$ matches the within-prompt covariance of excess entropy and reward, out of the windows where $S$ is significant. ``--'': not trained that far.}
\label{tab:phases}
\begin{adjustbox}{max width=\textwidth}
\begin{tabular}{lrrrrrrrrrrrrrr}
\toprule
 & & \multicolumn{7}{c}{steps 0--100} & \multicolumn{2}{c}{100--200} & \multicolumn{2}{c}{200--500} & & \\
\cmidrule(lr){3-9}\cmidrule(lr){10-11}\cmidrule(lr){12-13}
run & last & $\Delta\mathcal{H}$ & $W$ & $S$ & $S/\Delta\mathcal{H}$ & $S_{\mathrm{comp}}$ & $S_{\mathrm{within}}$ & $S_{\mathrm{within}}/\Delta\mathcal{H}$ & $W$ & $S$ & $W$ & $S$ & $\mathcal{H}_{\mathrm{last}}$ & sign \\
\midrule
GRPO & 500 & $-$0.508 & $-$0.044 & $-$0.464 & 91\% & $-$0.160 & $-$0.304 & 60\% & $-$0.038 & $-$0.031 & $-$0.075 & $-$0.016 & 0.030 & 4/7 \\
GRPO+TIS & 150 & $-$0.490 & $-$0.035 & $-$0.456 & 93\% & $-$0.161 & $-$0.295 & 60\% & -- & -- & -- & -- & 0.180 & 3/3 \\
Clip-Higher & 200 & $-$0.487 & $-$0.031 & $-$0.456 & 94\% & $-$0.165 & $-$0.292 & 60\% & $-$0.036 & $-$0.034 & -- & -- & 0.142 & 4/4 \\
KL-Cov & 500 & $-$0.477 & $-$0.028 & $-$0.449 & 94\% & $-$0.162 & $-$0.287 & 60\% & $-$0.013 & $-$0.017 & $-$0.024 & $-$0.018 & 0.148 & 4/7 \\
Clip-Cov & 500 & $-$0.463 & $-$0.021 & $-$0.442 & 95\% & $-$0.160 & $-$0.282 & 61\% & $-$0.005 & $-$0.005 & $-$0.119 & $-$0.052 & 0.054 & 4/5 \\
DAPO & 500 & $-$0.506 & $-$0.045 & $-$0.461 & 91\% & $-$0.159 & $-$0.302 & 60\% & $-$0.032 & $-$0.020 & $-$0.020 & +0.036 & 0.159 & 5/9 \\
Llama-3.2-3B GRPO & 100 & $-$4.491 & $-$0.164 & $-$4.326 & 96\% & $-$2.258 & $-$2.068 & 46\% & -- & -- & -- & -- & 0.469 & 2/2 \\
\bottomrule
\end{tabular}
\end{adjustbox}
\end{table}

\begin{table}[H]
\centering
\caption{Single-seed runs: ledger of every probed 50-step window (nats). ``trunc.\ share'' and ``non-ASCII share'' are the token shares of the two categories before and after the window; $\mathrm{Cov}(\tilde h,r)$ is the within-prompt covariance of excess entropy and reward at the start of the window (summed over prompts), used for the sign test of \cref{sec:law}.}
\label{tab:intervals}
\begin{adjustbox}{max width=\textwidth}
\begin{tabular}{lrrrrrrrrr}
\toprule
interval & $\Delta\mathcal{H}$ & $W$ [95\% CI] & $S$ [95\% CI] & $S_{\mathrm{comp}}$ & $S_{\mathrm{within}}$ & trunc.\ share & non-ASCII share & length & $\mathrm{Cov}(\tilde h, r)$ \\
\midrule
\multicolumn{10}{l}{\textbf{GRPO}} \\
0$\to$50 & $-$0.461 & $-$0.025 [$-$0.026, $-$0.024] & $-$0.436 [$-$0.486, $-$0.390] & $-$0.159 & $-$0.277 & 0.24$\to$0.12 & 0.092$\to$0.002 & 1189$\to$1022 & $-$51.6 \\
50$\to$100 & $-$0.047 & $-$0.019 [$-$0.020, $-$0.019] & $-$0.028 [$-$0.033, $-$0.024] & $-$0.001 & $-$0.027 & 0.12$\to$0.12 & 0.002$\to$0.000 & 1022$\to$1010 & $-$3.1 \\
100$\to$150 & $-$0.039 & $-$0.021 [$-$0.021, $-$0.020] & $-$0.018 [$-$0.021, $-$0.015] & $-$0.001 & $-$0.017 & 0.12$\to$0.14 & 0.000$\to$0.000 & 1010$\to$1019 & $-$1.9 \\
150$\to$200 & $-$0.030 & $-$0.017 [$-$0.018, $-$0.017] & $-$0.013 [$-$0.016, $-$0.010] & $-$0.002 & $-$0.011 & 0.14$\to$0.16 & 0.000$\to$0.000 & 1019$\to$1035 & $-$0.1 \\
200$\to$250 & $-$0.029 & $-$0.020 [$-$0.021, $-$0.019] & $-$0.009 [$-$0.012, $-$0.006] & $-$0.001 & $-$0.008 & 0.16$\to$0.17 & 0.000$\to$0.000 & 1035$\to$1083 & +1.3 \\
250$\to$300 & $-$0.033 & $-$0.027 [$-$0.028, $-$0.026] & $-$0.006 [$-$0.008, $-$0.004] & $-$0.000 & $-$0.006 & 0.17$\to$0.18 & 0.000$\to$0.000 & 1083$\to$1104 & +1.0 \\
300$\to$350 & $-$0.015 & $-$0.014 [$-$0.015, $-$0.013] & $-$0.001 [$-$0.002, $-$0.000] & +0.000 & $-$0.001 & 0.18$\to$0.18 & 0.000$\to$0.000 & 1104$\to$1082 & +0.8 \\
350$\to$400 & $-$0.004 & $-$0.005 [$-$0.005, $-$0.005] & +0.001 [$-$0.000, +0.002] & +0.001 & +0.000 & 0.18$\to$0.15 & 0.000$\to$0.000 & 1082$\to$1057 & +0.4 \\
400$\to$450 & $-$0.006 & $-$0.006 [$-$0.006, $-$0.005] & $-$0.001 [$-$0.002, +0.000] & $-$0.000 & $-$0.000 & 0.15$\to$0.17 & 0.000$\to$0.000 & 1057$\to$1075 & +0.4 \\
450$\to$500 & $-$0.003 & $-$0.003 [$-$0.004, $-$0.003] & $-$0.000 [$-$0.001, +0.001] & +0.000 & $-$0.000 & 0.17$\to$0.15 & 0.000$\to$0.000 & 1075$\to$1088 & +0.8 \\
\midrule
\multicolumn{10}{l}{\textbf{GRPO+TIS}} \\
0$\to$50 & $-$0.463 & $-$0.023 [$-$0.024, $-$0.022] & $-$0.440 [$-$0.492, $-$0.393] & $-$0.162 & $-$0.278 & 0.24$\to$0.12 & 0.092$\to$0.001 & 1189$\to$1036 & $-$51.6 \\
50$\to$100 & $-$0.027 & $-$0.011 [$-$0.012, $-$0.011] & $-$0.016 [$-$0.020, $-$0.011] & +0.001 & $-$0.016 & 0.12$\to$0.10 & 0.001$\to$0.002 & 1036$\to$998 & $-$2.2 \\
100$\to$150 & $-$0.028 & $-$0.011 [$-$0.012, $-$0.011] & $-$0.017 [$-$0.021, $-$0.013] & $-$0.001 & $-$0.016 & 0.10$\to$0.11 & 0.002$\to$0.000 & 998$\to$986 & $-$1.7 \\
\midrule
\multicolumn{10}{l}{\textbf{Clip-Higher}} \\
0$\to$50 & $-$0.447 & $-$0.019 [$-$0.020, $-$0.018] & $-$0.428 [$-$0.481, $-$0.381] & $-$0.161 & $-$0.267 & 0.24$\to$0.13 & 0.092$\to$0.002 & 1189$\to$1058 & $-$51.6 \\
50$\to$100 & $-$0.040 & $-$0.012 [$-$0.012, $-$0.012] & $-$0.028 [$-$0.039, $-$0.019] & $-$0.004 & $-$0.024 & 0.13$\to$0.12 & 0.002$\to$0.000 & 1058$\to$1030 & $-$5.1 \\
100$\to$150 & $-$0.036 & $-$0.018 [$-$0.018, $-$0.017] & $-$0.018 [$-$0.022, $-$0.014] & $-$0.001 & $-$0.017 & 0.12$\to$0.13 & 0.000$\to$0.000 & 1030$\to$1043 & $-$1.2 \\
150$\to$200 & $-$0.034 & $-$0.018 [$-$0.018, $-$0.017] & $-$0.016 [$-$0.020, $-$0.013] & $-$0.001 & $-$0.015 & 0.13$\to$0.15 & 0.000$\to$0.000 & 1043$\to$1016 & $-$0.8 \\
\midrule
\multicolumn{10}{l}{\textbf{KL-Cov}} \\
0$\to$50 & $-$0.429 & $-$0.017 [$-$0.018, $-$0.016] & $-$0.412 [$-$0.466, $-$0.363] & $-$0.153 & $-$0.259 & 0.24$\to$0.12 & 0.092$\to$0.005 & 1189$\to$1029 & $-$51.6 \\
50$\to$100 & $-$0.048 & $-$0.011 [$-$0.012, $-$0.011] & $-$0.037 [$-$0.054, $-$0.024] & $-$0.010 & $-$0.028 & 0.12$\to$0.11 & 0.005$\to$0.001 & 1029$\to$1002 & $-$11.5 \\
100$\to$150 & $-$0.019 & $-$0.007 [$-$0.007, $-$0.007] & $-$0.012 [$-$0.021, $-$0.006] & $-$0.002 & $-$0.010 & 0.11$\to$0.10 & 0.001$\to$0.000 & 1002$\to$995 & $-$1.0 \\
150$\to$200 & $-$0.011 & $-$0.006 [$-$0.006, $-$0.006] & $-$0.005 [$-$0.011, +0.004] & $-$0.001 & $-$0.004 & 0.10$\to$0.12 & 0.000$\to$0.000 & 995$\to$988 & $-$1.5 \\
200$\to$250 & $-$0.020 & $-$0.008 [$-$0.008, $-$0.007] & $-$0.013 [$-$0.021, $-$0.007] & $-$0.001 & $-$0.012 & 0.12$\to$0.13 & 0.000$\to$0.000 & 988$\to$1007 & +1.7 \\
250$\to$300 & $-$0.007 & $-$0.005 [$-$0.006, $-$0.005] & $-$0.001 [$-$0.005, +0.002] & +0.000 & $-$0.001 & 0.13$\to$0.13 & 0.000$\to$0.000 & 1007$\to$1015 & +1.5 \\
300$\to$350 & $-$0.009 & $-$0.003 [$-$0.003, $-$0.003] & $-$0.006 [$-$0.009, $-$0.002] & $-$0.000 & $-$0.005 & 0.13$\to$0.14 & 0.000$\to$0.000 & 1015$\to$1062 & +0.7 \\
350$\to$400 & +0.003 & +0.002 [+0.002, +0.003] & +0.001 [$-$0.003, +0.004] & $-$0.001 & +0.002 & 0.14$\to$0.15 & 0.000$\to$0.000 & 1062$\to$1093 & +0.5 \\
400$\to$450 & +0.004 & $-$0.002 [$-$0.002, $-$0.002] & +0.006 [+0.003, +0.009] & +0.002 & +0.004 & 0.15$\to$0.12 & 0.000$\to$0.000 & 1093$\to$1079 & +0.4 \\
450$\to$500 & $-$0.014 & $-$0.008 [$-$0.009, $-$0.008] & $-$0.005 [$-$0.008, $-$0.002] & $-$0.000 & $-$0.005 & 0.12$\to$0.13 & 0.000$\to$0.000 & 1079$\to$1099 & +0.5 \\
\midrule
\multicolumn{10}{l}{\textbf{Clip-Cov}} \\
0$\to$50 & $-$0.426 & $-$0.014 [$-$0.015, $-$0.013] & $-$0.412 [$-$0.465, $-$0.365] & $-$0.157 & $-$0.255 & 0.24$\to$0.11 & 0.092$\to$0.002 & 1189$\to$1041 & $-$51.6 \\
50$\to$100 & $-$0.037 & $-$0.007 [$-$0.007, $-$0.007] & $-$0.030 [$-$0.041, $-$0.020] & $-$0.003 & $-$0.027 & 0.11$\to$0.12 & 0.002$\to$0.001 & 1041$\to$1030 & $-$8.6 \\
100$\to$150 & $-$0.009 & $-$0.003 [$-$0.003, $-$0.003] & $-$0.005 [$-$0.011, +0.001] & +0.001 & $-$0.006 & 0.12$\to$0.12 & 0.001$\to$0.001 & 1030$\to$1028 & +0.5 \\
150$\to$200 & $-$0.002 & $-$0.002 [$-$0.002, $-$0.002] & +0.000 [$-$0.007, +0.008] & $-$0.000 & +0.000 & 0.12$\to$0.10 & 0.001$\to$0.000 & 1028$\to$1004 & $-$0.9 \\
200$\to$250 & $-$0.006 & $-$0.004 [$-$0.005, $-$0.004] & $-$0.001 [$-$0.009, +0.006] & +0.002 & $-$0.003 & 0.10$\to$0.08 & 0.000$\to$0.000 & 1004$\to$1010 & +2.2 \\
250$\to$300 & $-$0.073 & $-$0.038 [$-$0.040, $-$0.036] & $-$0.035 [$-$0.041, $-$0.029] & $-$0.003 & $-$0.032 & 0.08$\to$0.12 & 0.000$\to$0.000 & 1010$\to$1069 & $-$0.8 \\
300$\to$350 & $-$0.046 & $-$0.034 [$-$0.035, $-$0.032] & $-$0.012 [$-$0.015, $-$0.009] & $-$0.001 & $-$0.012 & 0.12$\to$0.14 & 0.000$\to$0.000 & 1069$\to$1117 & $-$1.3 \\
350$\to$400 & $-$0.024 & $-$0.022 [$-$0.023, $-$0.020] & $-$0.002 [$-$0.005, $-$0.000] & $-$0.000 & $-$0.002 & 0.14$\to$0.15 & 0.000$\to$0.000 & 1117$\to$1138 & +0.7 \\
400$\to$450 & $-$0.009 & $-$0.009 [$-$0.010, $-$0.009] & $-$0.000 [$-$0.002, +0.002] & $-$0.000 & +0.000 & 0.15$\to$0.17 & 0.000$\to$0.000 & 1138$\to$1134 & $-$1.0 \\
450$\to$500 & $-$0.013 & $-$0.012 [$-$0.013, $-$0.011] & $-$0.001 [$-$0.003, +0.001] & +0.000 & $-$0.001 & 0.17$\to$0.16 & 0.000$\to$0.000 & 1134$\to$1131 & $-$0.4 \\
\midrule
\multicolumn{10}{l}{\textbf{DAPO}} \\
0$\to$50 & $-$0.458 & $-$0.025 [$-$0.027, $-$0.024] & $-$0.433 [$-$0.477, $-$0.389] & $-$0.158 & $-$0.275 & 0.22$\to$0.07 & 0.095$\to$0.001 & 1181$\to$941 & $-$51.3 \\
50$\to$100 & $-$0.048 & $-$0.020 [$-$0.021, $-$0.020] & $-$0.028 [$-$0.036, $-$0.021] & $-$0.002 & $-$0.026 & 0.07$\to$0.06 & 0.001$\to$0.000 & 941$\to$905 & $-$6.5 \\
100$\to$150 & $-$0.025 & $-$0.015 [$-$0.015, $-$0.014] & $-$0.010 [$-$0.014, $-$0.006] & +0.001 & $-$0.011 & 0.06$\to$0.04 & 0.000$\to$0.001 & 905$\to$876 & $-$2.8 \\
150$\to$200 & $-$0.028 & $-$0.017 [$-$0.018, $-$0.017] & $-$0.010 [$-$0.013, $-$0.007] & +0.001 & $-$0.011 & 0.04$\to$0.03 & 0.001$\to$0.000 & 876$\to$876 & $-$0.6 \\
200$\to$250 & $-$0.009 & $-$0.007 [$-$0.007, $-$0.006] & $-$0.002 [$-$0.004, +0.000] & +0.001 & $-$0.003 & 0.03$\to$0.01 & 0.000$\to$0.000 & 876$\to$890 & $-$0.6 \\
250$\to$300 & $-$0.028 & $-$0.023 [$-$0.024, $-$0.022] & $-$0.005 [$-$0.006, $-$0.003] & +0.000 & $-$0.005 & 0.01$\to$0.01 & 0.000$\to$0.000 & 890$\to$895 & $-$1.6 \\
300$\to$350 & +0.007 & +0.002 [+0.002, +0.003] & +0.005 [+0.003, +0.007] & $-$0.000 & +0.005 & 0.01$\to$0.01 & 0.000$\to$0.000 & 895$\to$906 & $-$1.0 \\
350$\to$400 & $-$0.000 & $-$0.003 [$-$0.003, $-$0.002] & +0.003 [+0.000, +0.005] & +0.000 & +0.002 & 0.01$\to$0.01 & 0.000$\to$0.001 & 906$\to$837 & $-$1.0 \\
400$\to$450 & +0.007 & $-$0.003 [$-$0.003, $-$0.002] & +0.009 [+0.006, +0.014] & $-$0.000 & +0.010 & 0.01$\to$0.01 & 0.001$\to$0.001 & 837$\to$776 & $-$1.1 \\
450$\to$500 & +0.038 & +0.013 [+0.010, +0.016] & +0.025 [+0.020, +0.029] & +0.004 & +0.021 & 0.01$\to$0.02 & 0.001$\to$0.008 & 776$\to$642 & $-$0.6 \\
\midrule
\multicolumn{10}{l}{\textbf{Llama-3.2-3B GRPO}} \\
0$\to$50 & $-$4.014 & $-$0.105 [$-$0.109, $-$0.101] & $-$3.909 [$-$4.142, $-$3.702] & $-$2.253 & $-$1.655 & 0.44$\to$0.08 & 0.017$\to$0.134 & 1063$\to$639 & $-$207.3 \\
50$\to$100 & $-$0.477 & $-$0.059 [$-$0.061, $-$0.057] & $-$0.418 [$-$0.560, $-$0.300] & $-$0.005 & $-$0.412 & 0.08$\to$0.05 & 0.134$\to$0.155 & 639$\to$600 & $-$6.3 \\
\bottomrule
\end{tabular}
\end{adjustbox}
\end{table}

\section{Reproduction and Evaluation}
\label{app:repro}

\begin{figure}[H]
\centering
\includegraphics[width=0.9\textwidth]{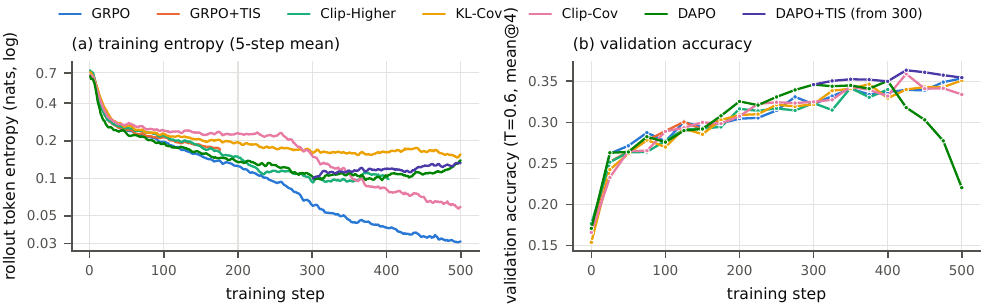}
\caption{Training entropy and validation accuracy of the single-seed Qwen2.5-Math-1.5B runs. DAPO collapses after step 400; DAPO+TIS restarts from DAPO's step-300 checkpoint with truncated importance sampling. GRPO+TIS and Clip-Higher were paused at steps 176 and 403.}
\label{fig:curves}
\end{figure}

\begin{table}[H]
\centering
\caption{Single-seed runs: test accuracy (\%) at temperature 0.6: average over 256 samples (AIME, AMC) or 4 samples (others), and pass@256. $\Ent$: training entropy at that step. Checkpoints are selected on the validation set; DAPO's step 500 is shown to document the collapse.}
\label{tab:eval}
\begin{adjustbox}{max width=\textwidth}
\begin{tabular}{lrrrrrrrrrr}
\toprule
model & AIME24 & AIME25 & AMC23 & MATH500 & Minerva & Olym. & avg & \multicolumn{2}{c}{pass@256} & $\mathcal{H}$ \\
 & & & & & & & & AIME24 & AIME25 & \\
\midrule
Qwen2.5-Math-1.5B base & 6.7 & 3.6 & 30.0 & 31.7 & 7.6 & 20.3 & 16.6 & 70.0 & 50.0 & -- \\
GRPO, step 500 & 13.7 & 10.9 & 60.0 & 75.5 & 29.8 & 37.4 & 37.9 & 50.0 & 63.3 & 0.031 \\
DAPO, step 400 & 12.6 & 9.7 & 56.3 & 73.5 & 31.4 & 34.0 & 36.2 & 53.3 & 53.3 & 0.102 \\
DAPO, step 500 (collapsed) & 3.7 & 2.5 & 37.6 & 59.8 & 23.2 & 24.9 & 25.3 & 36.7 & 30.0 & 0.141 \\
DAPO+TIS, step 450 & 15.7 & 10.4 & 60.2 & 75.8 & 30.3 & 36.6 & 38.2 & 60.0 & 60.0 & 0.127 \\
KL-Cov, step 500 & 14.7 & 10.2 & 57.6 & 76.0 & 32.3 & 36.6 & 37.9 & 63.3 & 63.3 & 0.157 \\
Clip-Cov, step 350 & 14.8 & 10.0 & 55.3 & 76.1 & 30.6 & 37.9 & 37.5 & 63.3 & 53.3 & 0.105 \\
\midrule
Llama-3.2-3B-Instruct base & 6.1 & 0.6 & 24.5 & 41.5 & 15.0 & 14.0 & 17.0 & 40.0 & 36.7 & -- \\
\bottomrule
\end{tabular}
\end{adjustbox}
\end{table}

\textbf{Public protocol.} Under the protocol of \citet{liu2025understanding} (Oat evaluation suite and grader, Qwen-Math template, greedy, 3000 new tokens, one A100), the base model scores 16.7 / 34.9 / 32.6 / 14.3 / 22.4 on AIME24 / AMC / MATH500 / Minerva / OlympiadBench (average 24.2), against the reported 20.0 / 32.5 / 33.0 / 12.5 / 22.8 (24.2), and the public Oat-Zero-1.5B checkpoint scores 16.7 / 53.0 / 75.0 / 25.0 / 36.7 (41.3), against the reported 20.0 / 53.0 / 74.2 / 25.7 / 37.6 (42.1). AIME has 30 problems and AMC 83, so one problem moves these benchmarks by 3.3 and 1.2 points. Greedy scores of the same checkpoint differ by up to 1.4 points between GPU types and avg@16 by about 0.2, which is why the method comparison uses avg@16 as its main metric and evaluates every compared checkpoint on the same GPU type; the one exception is the 64 samples per problem of the public Oat-Zero-1.5B checkpoint, drawn on B200.

\textbf{Earlier protocol and sanity checks.} The single-seed runs were evaluated at temperatures 0.6 and 1.0 on six benchmarks (\cref{tab:eval}). GRPO consumes 67\% of its entropy in the first 200 gradient updates (step 50), close to the 73\% reported by \citet{cui2025entropy}. At temperature 1, 9.2\% of the base model's responses in the first training step are multilingual gibberish, and none of them is rewarded.

\textbf{Engine mismatch and TIS.} The KL divergence between the token probabilities of the rollout engine and the training engine stays around $3\times10^{-4}$ for GRPO. For DAPO it starts to grow at about step 240 and reaches 0.195 at step 500, followed by rising gradient norms, shorter responses and a drop in validation accuracy. Restarting from DAPO's step-300 checkpoint with token-level truncated importance sampling \citep{yao2025tis} keeps the gradient norm around 0.09 and reaches a validation accuracy of 0.355 at step 500, against 0.221 without correction, although the mismatch still grows fourfold (to $1.2\times10^{-2}$). KL-Cov, which does not clip the probability ratio, shows gradient-norm spikes up to $3\times10^5$ starting at the step where its mismatch jumps. Seed 0 of GRPO on one A100 without TIS collapses the same way: its entropy falls to 0.036 by about step 360, the mismatch grows six-fold (0.0019 to 0.0114 between steps 200 and 500), the gradient norm rises from 0.04 to 1.0, and validation accuracy drops from 0.324 to 0.203. The three GRPO+TIS seeds reach equally low entropy (0.043--0.055) without collapsing. The method runs and Llama therefore use TIS.

\section{Language Drift of Llama-3.2-3B-Instruct}
\label{app:drift}

At temperature 1, 20.2\% of the responses of Llama-3.2-3B-Instruct at step 1 turn into English word salad and run to the length limit (single-seed run). Across three seeds the probe entropy falls from 4.98 nats to 0.52--0.82 by step 100, with composition accounting for 57--62\% of the drop and selection within categories for \Swithinsharellama\%, above the 20\% that we fixed in advance as the threshold for a second model family. Its non-ASCII responses are mostly Chinese reasoning (\cref{tab:drift}).

\begin{table}[H]
\centering
\caption{Single-seed run: training rollouts of Llama-3.2-3B-Instruct (GRPO+TIS): share of responses in which more than 10\% of the characters are Chinese, mean reward of these and of the other responses, and the number of prompts whose 8 responses mix the two languages or are all Chinese. Rollouts of steps that were retrained after a resume are those of the final run.}
\label{tab:drift}
\begin{tabular}{rrrrrr}
\toprule
step & Chinese share & reward (Chinese) & reward (other) & mixed prompts & all-Chinese prompts \\
\midrule
1 & 0.075 & 0.020 & 0.088 & 42/256 & 0/256 \\
10 & 0.084 & 0.017 & 0.104 & 42/256 & 2/256 \\
25 & 0.143 & 0.068 & 0.166 & 41/256 & 7/256 \\
50 & 0.165 & 0.101 & 0.186 & 23/255 & 22/255 \\
75 & 0.177 & 0.086 & 0.178 & 14/256 & 34/256 \\
100 & 0.217 & 0.097 & 0.195 & 3/256 & 53/256 \\
125 & 0.207 & 0.142 & 0.211 & 0/256 & 53/256 \\
150 & 0.145 & 0.199 & 0.277 & 2/256 & 36/256 \\
175 & 0.188 & 0.127 & 0.268 & 6/256 & 43/256 \\
200 & 0.209 & 0.196 & 0.285 & 3/256 & 51/256 \\
225 & 0.178 & 0.121 & 0.273 & 3/256 & 43/256 \\
\bottomrule
\end{tabular}
\end{table}

\section{Additional Related Work}
\label{app:related}

\textbf{Training--inference mismatch.} The rollout engine and the trainer assign different probabilities to the same tokens (\cref{app:repro}). \citet{li2026refresh} separate this mismatch into a lag, which a weight refresh removes, and an engine discrepancy, which survives every refresh. Ours is of the second kind, since the rollout engine receives the current weights at every step, and we correct it with truncated importance sampling \citep{yao2025tis}. On looped transformers, \citet{lu2026scalerlt} remove the floating-point part of the discrepancy by replaying the rollout's own computation schedule in the learner.

\textbf{Diversity under RL fine-tuning beyond language.} RL fine-tuning also reduces output diversity in text-to-image flow models, where \citet{li2026late} locate the loss in the first high-noise sampling steps.

\section{Data and Code Availability}

The code and the configurations of all runs will be released upon publication. All models and datasets are public (\cref{sec:setup}).

\section{Use of AI Assistants}

The experiment code, the analysis scripts and a first draft of this paper were written with the help of an AI coding assistant under the authors' direction. All numbers in the tables, figures and text are generated from the training, probe and evaluation logs by analysis scripts, and all references were checked against their sources.

\end{document}